\documentclass{article}

\usepackage{needspace}
\usepackage{graphicx}
\usepackage{setspace}
\usepackage{amsmath}
\usepackage{geometry}
\usepackage{amssymb}
\usepackage{booktabs}
\usepackage{hyperref}

\newcommand{\paratitle}[1]{\vspace{1.2ex}\noindent\textbf{#1}}
\newcommand{\ie}{{i.e., }}

\begin{document}
\title{Ontology World Models}

\author{Jingyuan Wang$^{1}$, Dayan Pan$^{1}$, Lin William Cong$^2$, Xiaojian Wang$^3$ \\
1. BIGSCity Lab, School of Computer Science and Engineering, Beihang University.\\
2. Nanyang Technological University\\
3. Ontology World
}
\date{Dec. 2026}

\maketitle

\begin{abstract}
Large language model (LLM) agents are increasingly capable of reasoning, tool use, and multi-step task execution.
However, their ability to act reliably in external environments remains limited by the lack of an explicit, unified representation of the world in which they operate.
Existing approaches primarily expose environmental information through prompts, tool descriptions, retrieval, protocols, and accumulated experience.
These methods improve information access but leave the global structure, operational constraints, and boundaries of the agent-accessible world largely implicit.

We introduce Ontology World Models (OWMs), a framework that repositions ontology from a semantic layer for data and knowledge to an explicit model of the world in which an agent acts.
An OWM organizes world knowledge into three complementary layers: World Vocabulary, World Grammar, and World Semantics.
Together, these layers describe the entities and resources that exist, the actions and transitions that are permitted, and the constraints and meanings that govern their use.
In particular, OWM makes the boundary of the agent-accessible world explicit, providing a structured basis for determining not only what an agent can do, but also which actions and resources fall outside its operational scope.

Building on this representation, we develop an OWM-native Agent architecture in which the OWM specifies the operating environment and a dedicated Harness grounds this specification in concrete resources, maintains runtime state, and constrains execution.
We further present a framework for automated OWM construction, validation, grounding, continual evolution, and recursive self-improvement.
Finally, we extend OWM with a predictive world model for outcome prediction, impact prediction, and trajectory simulation and evaluation, and instantiate it in economic environments using Economic World Models (EWMs).
This implementation models interactions among heterogeneous economic agents and market mechanisms to generate counterfactual rollouts and provide forward-looking information for optimization and decision making before real-world execution.

OWM provides a conceptual and architectural foundation for making the agent-accessible world explicit, structured, and operationally actionable.
It also identifies a path toward agents that reason not only about task goals, but also about the possibilities, constraints, and consequences of acting within a defined world.
\end{abstract}

\tableofcontents

\newpage

\section{Introduction}

Large language models (LLMs) have enabled agents to move beyond text generation toward interacting with external environments.
By combining language understanding, reasoning, tool invocation, and memory, LLM agents can retrieve information, manipulate digital resources, and execute multi-step tasks.
Their effectiveness, however, depends not only on their reasoning capabilities, but also on whether they possess an adequate representation of the environment in which they are expected to act.
When entering a new environment, an agent may encounter unfamiliar tools, data sources, services, operational rules, and dependencies among available resources.
Although the underlying LLM may possess extensive general knowledge, it does not necessarily know which resources are available in the current environment, how those resources are related, which actions are permitted, or what conditions must hold for an operation to succeed.
The agent must therefore reason about a world whose operational structure is only partially visible to it.

We characterize this limitation through two related challenges.
The first is \emph{World-content Blindness}: the agent lacks an explicit and integrated understanding of what exists in its accessible environment.
It must discover relevant entities, data, tools, services, and their relationships, often from fragmented descriptions.
The second is \emph{World-boundary Blindness}: the agent lacks an explicit understanding of where its accessible world ends.
It may assume that an unavailable resource exists, attempt an unsupported operation, or construct a plan that cannot be executed under the actual environmental constraints.
The first challenge concerns the content of the world; the second concerns the scope of what can be accessed and done.

Existing agent systems address these challenges through several complementary mechanisms.
Explicit context injection places tool descriptions, API specifications, and operational instructions directly into the model context.
Retrieval-based methods select task-relevant information on demand.
Protocols standardize the discovery and invocation of external capabilities, while memory and interactive exploration allow agents to accumulate environmental knowledge through experience.
These mechanisms are valuable and will remain important components of agent systems.
Nevertheless, they primarily address how information about the environment is delivered to the model, rather than how the environment itself is represented as a coherent whole.
Resources may be described individually without an explicit account of their global relationships, operational dependencies, constraints, and boundaries.

This observation motivates a different question: instead of continuously providing an agent with more descriptions of individual resources, can we give it an explicit model of the world in which those resources are situated?
We revisit ontology as a candidate answer.
Historically, ontology has provided formal descriptions of concepts, relations, and constraints.
In computer science, however, its practical role has often centered on knowledge representation, semantic interoperability, and data access.
We argue that the rise of LLM agents creates an opportunity to extend this role: ontology can serve as an explicit world model that defines the entities, actions, transitions, constraints, and semantic interpretations relevant to an agent's operation.

We call this framework the \emph{Ontology World Model} (OWM).
An OWM is not merely an ontology attached to an agent, nor is it simply a catalog of available tools.
It is an explicit, structured description of the agent-accessible world, intended to support both reasoning and action.
Its representation is organized into three complementary layers: \emph{World Vocabulary}, which defines the entities, types, properties, and relations that constitute the world; \emph{World Grammar}, which specifies the actions, transitions, preconditions, and constraints governing valid behavior; and \emph{World Semantics}, which establishes the meanings and interpretations required to use the represented elements consistently.
Together, these layers describe not only what the world contains, but also how its elements can interact and under which conditions an action is valid.

A central aspect of OWM is the explicit representation of the boundary of the agent-accessible world.
An OWM does not attempt to describe everything that exists in reality.
Instead, it specifies a bounded operational scope relevant to the agent and its tasks.
Resources and actions that cannot be established within this scope should not be assumed to be available for execution.
This distinction provides a structural basis for constraining agent behavior: the agent can optimize its decisions within a defined feasible space, rather than generating plans over an implicitly unlimited set of possibilities.

To make this representation operational, we introduce an \emph{OWM-native Agent} architecture.
The LLM provides general-purpose reasoning, the OWM specifies the operating environment, and the Harness realizes this specification at runtime.
Through grounding, state management, orchestration, execution, and monitoring, the Harness connects abstract world elements to concrete resources and maintains the consistency between planned actions and the actual environment.
Memory preserves execution experience, which can subsequently be reused to improve future planning and to form higher-level skills.
This architecture separates the specification of what is possible from the mechanisms that realize and enforce those possibilities during execution.

An explicit world model must also remain consistent with an environment that changes over time.
We therefore present a framework for constructing and evolving OWMs from heterogeneous resources.
Structured interfaces and schemas, semi-structured documents, metadata-enriched resources, and unstructured content provide different forms of evidence for world construction.
An OWM Construction Agent extracts and integrates this evidence, while validation and grounding help distinguish supported descriptions from unsupported inferences.
Continual evolution incorporates newly available resources and environmental changes.
Recursive Self-Improvement further allows the construction process itself to be evaluated and refined based on previous construction outcomes.

Finally, explicit world structure establishes a foundation for predictive decision making.
Knowing which actions are permitted does not, by itself, reveal what will happen after an action or whether the resulting state will help complete a task.
To address this gap, we introduce an \emph{OWM-based Predictive World Model} that learns from execution data and provides three complementary capabilities: Outcome Prediction estimates the immediate consequences of candidate actions.
Impact Prediction estimates the future task value of the resulting states.
Trajectory Simulation and Evaluation predicts and assesses the consequences of complete candidate action paths.
We instantiate this model in economic environments using Economic World Models (EWMs)~\cite{han2026economic}, with a firm's foreign-exchange purchase task illustrating how heterogeneous economic agents and endogenous market clearing generate counterfactual rollouts for decision evaluation and how execution records support training, calibration, and real-world alignment.
Integrated into the orchestration and control mechanism of the OWM-native Harness, the predictive model supplies forward-looking information to a Solver, allowing candidate solutions to be compared, ranked, or pruned before costly real-world execution.

\begin{figure*}[t]
    \centering
    \includegraphics[width=0.9\textwidth]
    {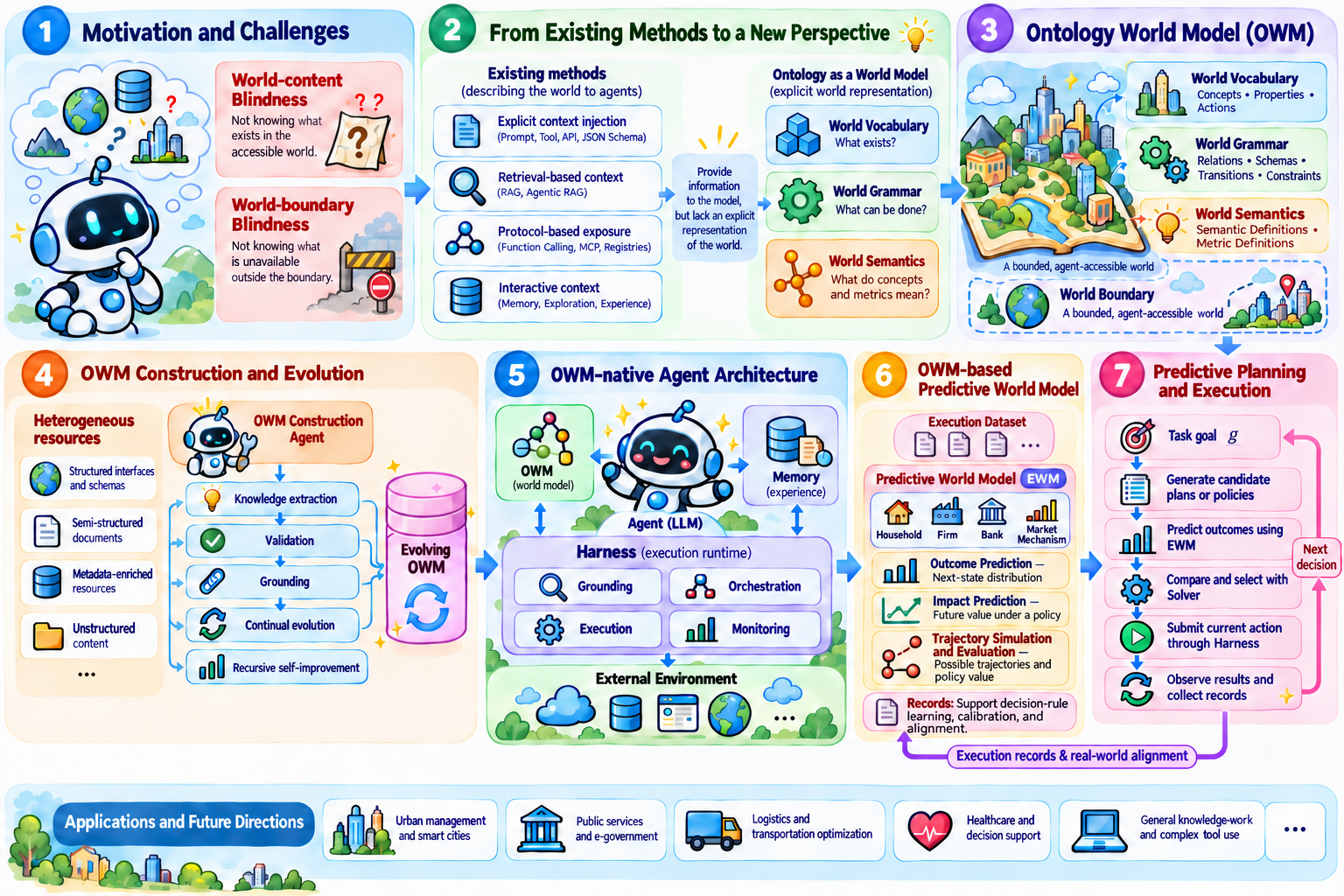}
    \caption{Overview of the Ontology World Model (OWM) framework.
    The framework addresses the limitations of existing approaches to describing the world to agents, establishes an explicit representation through World Vocabulary, World Grammar, and World Semantics, and integrates world construction and evolution, OWM-native agent architecture, and predictive world modeling, instantiated through EWM in economic environments, to support constrained planning and decision making.}
    \label{fig:owm_overview}
\end{figure*}

Figure~\ref{fig:owm_overview} provides an overview of the OWM framework and its major components, illustrating how explicit world representation connects agent execution, world model construction and evolution, and predictive decision making.
The contributions of this paper are fourfold:

\begin{itemize}
    \item \textbf{A world-modeling perspective on ontology.} We introduce Ontology World Models as an explicit representation of the agent-accessible world, organized into World Vocabulary, World Grammar, and World Semantics.
    We emphasize the representation of operational constraints and world boundaries, extending the role of ontology beyond semantic organization and data access.

    \item \textbf{An OWM-native Agent architecture.} We describe how the OWM, LLM, Harness, memory, and external resources interact.
    The architecture separates world specification from runtime realization and provides a basis for grounding actions, maintaining state, and constraining execution within the defined feasible space.

    \item \textbf{A framework for OWM construction and evolution.} We organize heterogeneous resource processing, OWM-guided knowledge extraction, validation, grounding, continual evolution, and recursive self-improvement into a unified construction framework.

    \item \textbf{A predictive extension for optimization and decision making.} We introduce an OWM-based Predictive World Model with three operating modes: Outcome Prediction, Impact Prediction, and Trajectory Simulation and Evaluation.
    We formulate its relationship with the Solver and explain how predictive estimates can support solution search and reduce reliance on costly real-world exploration.
\end{itemize}

The remainder of this paper is organized as follows.
Section~2 introduces the motivation and examines existing approaches to describing the world to agents.
Section~3 revisits the role of ontology in computer science and discusses its renewed relevance to LLM agents.
Section~4 presents the OWM framework and its three representational layers.
Section~5 describes the OWM-native Agent architecture and its execution mechanisms.
Section~6 develops the framework for OWM construction and evolution.
Section~7 introduces the OWM-based Predictive World Model, including its operating modes, an EWM implementation for economic environments, and training, calibration, and real-world alignment integrated with the Solver and Harness.
The final sections discuss the implications, limitations, and future directions of the proposed framework.

\section{Motivation and Idea}

\subsection{The ``Unfamiliar World'' Dilemma of Agents}

Large language model (LLM) agents extend the reasoning capabilities of foundation models beyond text generation, enabling them to access external data, invoke tools and interact with complex environments~\cite{yao2023react,schick2023toolformer}.
Yet when an agent is deployed in a new environment, it faces a fundamental limitation: it may be highly capable at reasoning, while knowing very little about the world in which it must act.
In this sense, an agent resembles a newborn entering an unfamiliar world, with no explicit knowledge of its structure, resources or boundaries.
Under this condition, an agent typically faces two challenges:

\begin{itemize}
  \item {\bf World-content Blindness:} The first challenge is that {\bf an agent does not know what exists in its environment}.
  It must identify what data, tools, services and entities are available, what functions they provide, how they can be accessed, what constraints govern their use, and how they relate to one another.
  Current agent systems typically address this problem by placing descriptions of available resources into the model context, such as prompts, tool schemas and API documentation~\cite{schick2023toolformer,qin2024toolllm}.
  However, such enumerative descriptions quickly become verbose and redundant as the environment grows.
  This creates a practical bottleneck: {\em a finite context window must carry an increasingly large and heterogeneous description of the external world}.

  \item {\bf World-boundary Blindness:} A deeper challenge is that {\bf an agent does not know what does not exist}.
  It lacks an explicit representation of the boundary of its accessible world.
  When planning a task, the model may not be able to determine whether the required data, tool or operation is actually available.
  This problem is closely related to the distinction between open-world and closed-world reasoning: under an open-world assumption, missing information cannot be interpreted as false, whereas a bounded execution environment requires the agent to reason over a finite set of available resources and operations~\cite{reiter1978closedworld,poole2023aifca}.
  The resulting mismatch is fundamental: {\em the model reasons in an open world, but the agent must act in a bounded one}.
  World-boundary blindness can therefore lead to unreliable behaviour, such as assuming the existence of unavailable tools or resources and constructing plans that cannot be executed.
\end{itemize}

Humans confronted with an unfamiliar environment often respond through cautious exploration, gradually learning its structure through observation, interaction and feedback.
Recent work on autonomous exploration and experience-driven improvement in LLM agents follows a similar strategy.
Voyager, for example, continuously explores an open-ended environment and accumulates reusable skills, while Reflexion uses interaction feedback and episodic memory to improve subsequent decisions~\cite{wang2024voyager,shinn2023reflexion}.
Such approaches can reduce uncertainty, but they are inherently costly and may require extensive trial and error before a stable representation of the environment emerges.
What is therefore needed is a more explicit representation that tells an agent not only what is available, but also what is possible and where the boundaries of its accessible world lie.

\subsection{Methods for Describing the World to Agents}

To operate in an unfamiliar environment, an agent must first be told what world it is acting in.
Existing approaches largely achieve this by exposing environmental information to the LLM through context.
These approaches range from explicit tool descriptions and API schemas to retrieval, standardized tool protocols and interaction-based memory.

\begin{figure*}[t]
    \centering
    \includegraphics[width=0.8\textwidth]{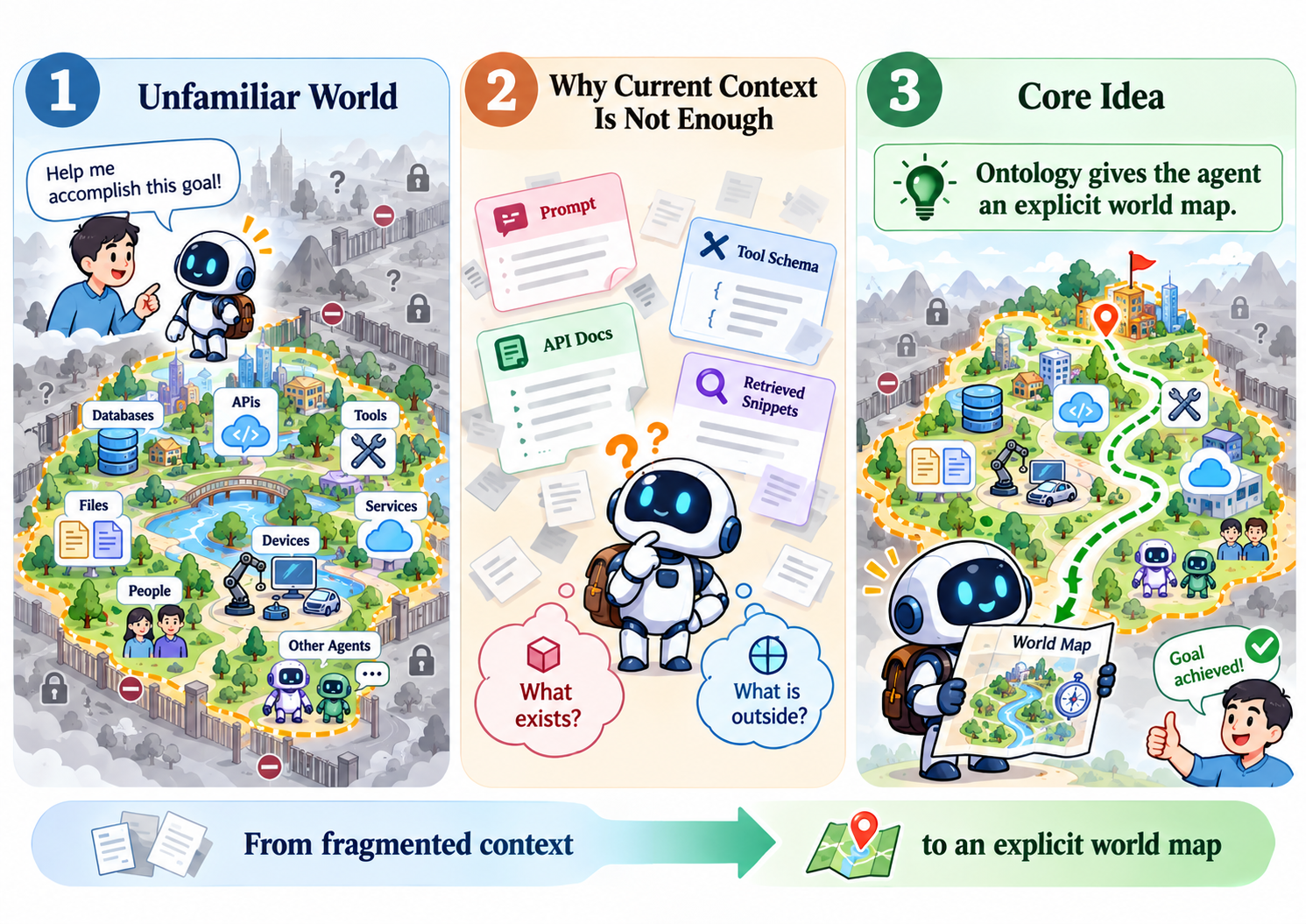}
    \caption{Motivation for Ontology World Models. When entering an unfamiliar environment, an agent faces both World-content Blindness and World-boundary Blindness. Existing context-based methods provide fragmented descriptions and do not explicitly represent the boundary of the accessible world. OWM addresses this problem by providing the agent with an explicit world map.}
    \label{fig:motivation_owm}
\end{figure*}

\begin{itemize}
\item {\bf Explicit context injection.} The most direct strategy is to place environmental information into the model context through system prompts~\cite{yao2023react}, tool descriptions and function specifications~\cite{schick2023toolformer,patil2024gorilla}, API descriptions~\cite{qin2024toolllm}, and structured schemas such as JSON Schema~\cite{jsonschema2020}.
This works well in small environments, but context grows rapidly as more tools and resources are introduced.

\item {\bf Retrieval-based context construction.} Retrieval reduces this burden by selecting only task-relevant information on demand.
RAG~\cite{lewis2020rag}, agentic RAG~\cite{deng2026agenticrag}, and dynamic tool retrieval~\cite{qin2024toolllm,patil2024gorilla} follow this paradigm, producing a smaller and more focused context.
The resulting view, however, is inherently partial and depends on what is retrieved for the current task.

\item {\bf Protocol-based environment exposure.} Protocols further standardize how external capabilities are discovered and invoked.
Function calling~\cite{schick2023toolformer}, tool repositories~\cite{qin2024toolllm}, and protocols such as MCP~\cite{mcp2026spec} provide structured interfaces to changing sets of tools and resources.
Yet the basic unit of representation remains the individual tool, rather than the environment as a whole.

\item {\bf Interaction-based context construction.} More recent systems acquire environmental knowledge through interaction.
Memory~\cite{park2023generative}, exploration~\cite{wang2024voyager}, and accumulated experience~\cite{shinn2023reflexion} allow agents to refine their understanding as they act.
Such representations are adaptive, but remain grounded in what the agent has observed and therefore cannot fully characterize the space of possible and impossible states and actions.
\end{itemize}

Taken together, these approaches mark a progression from {\em injecting} environmental information, to {\em retrieving} relevant context, to {\em standardizing} access to external capabilities, and finally to {\em learning} from interaction.
They have made agent systems more scalable and adaptive.
Yet the central problem remains: these methods improve how information about the environment reaches the model, rather than how the environment itself is represented.
The world is still exposed as fragmented tools, retrieved context and accumulated experience, with its global structure, constraints and boundaries left largely implicit.
What agents lack is not more context, but an explicit model of the world, its constraints and its boundaries.

\section{Rethinking Ontology: From Data Access to World Modeling}

If context-based methods determine what information reaches the model, a deeper question is how the world itself should be represented. {\bf Ontology} offers a natural starting point.

\subsection{Origin of Ontology}

The intellectual origin of {ontology} can be traced to Aristotle's \emph{Metaphysics}.
Although Aristotle did not use the term ``ontology'', he defined what he called \emph{first philosophy} as the study of ``being qua being''---that is, the study of beings insofar as they are beings, rather than as physical, mathematical or other particular kinds of objects~\cite{aristotleMetaphysics}.
Aristotle further sought to identify the most general categories through which beings can be characterized, including substance, quantity, quality and relation.
In this sense, the earliest ontological inquiry was concerned with a fundamental description of reality: what kinds of things exist and what general structures characterize their existence.

The term {\em ontology} was introduced much later in early modern philosophy and was subsequently systematized by Christian Wolff.
In his \emph{Philosophia Prima sive Ontologia} (1730), Wolff treated ontology as the most general part of metaphysics, concerned with being in its most general sense and with the principles that apply to all possible things.
Thus, from its philosophical origins, ontology was concerned not with data or representations of knowledge, but with the basic constituents, categories and organizing principles of reality itself.

This philosophical origin is important.
Ontology emerged centuries before modern computing and was not originally conceived as a mechanism for organizing data or supporting machine reasoning. {\em The purpose of ontology was more fundamental: to describe what exists and how the world is organized.}

\subsection{A Brief History of Ontology in Computer Science}

Having originated as a philosophical framework for describing what exists and how the world is organized, ontology later entered computer science and gradually took on new roles.
Its development can be understood along two dimensions: what part of the world it aims to model, and how such models are constructed.

\begin{itemize}

\item {\bf Ontology in Symbolic AI.} \textit{Role.} In early symbolic AI and knowledge-based systems, ontology was used as an explicit representation of domain knowledge~\cite{newell1982knowledge}.
Gruber defined an ontology as an ``explicit specification of a conceptualization''~\cite{gruber1993translation}, later refined by Studer \emph{et al.} as a ``formal, explicit specification of a shared conceptualization''~\cite{studer1998knowledge}.
Ontology therefore served as the knowledge foundation on which symbolic reasoning could operate.
The underlying ambition was broad: to formally capture the concepts, relations and rules needed to describe a domain, and ultimately to provide machines with a structured representation of knowledge about the world.

    \textit{Construction.} Ontologies in this period were constructed top-down by domain experts and knowledge engineers, who manually defined concepts, relations, axioms and rules.
    This approach worked in narrow and well-defined domains, but became difficult to scale as the modeled world grew larger and more dynamic.
    The knowledge-acquisition and maintenance burden thus became a major limitation of ontology-based AI systems.

\item {\bf Ontology in the Semantic Web.} \textit{Role.} The emergence of the World Wide Web shifted ontology from the knowledge foundation of a single AI system to a shared semantic layer for distributed information.
Building on ontology-based knowledge representation, the Semantic Web was proposed to organize and connect distributed information resources on the Web through machine-interpretable semantics~\cite{bernerslee2001semantic}.
RDF~\cite{rdf2014}, RDFS~\cite{rdfs2014} and OWL~\cite{owl2012} subsequently established a family of standardized representation languages for describing resources, classes, relations and logical constraints.
Ontology was thus used to connect heterogeneous descriptions distributed across the Web, rather than to construct one complete knowledge model within a single system.

    \textit{Construction.} Ontology engineering remained largely manual, but became more distributed and standardized.
    Different communities could develop domain-specific ontologies and publish them using shared representation languages such as RDFS and OWL.
    At the same time, ontology learning began to emerge as a way to extract concepts, relations and taxonomies semi-automatically from text, databases and Web resources, reducing the dependence on fully manual construction.

\item {\bf Ontology in Knowledge Graphs and Data Systems.} \textit{Role.} By the 2010s, the ambition of building a universally machine-understandable Web had weakened.
Ontology became increasingly embedded in practical infrastructures for semantic integration, ontology-based data access, domain modeling and knowledge graphs~\cite{spanos2012relational,schneider2020ontologies,kirrane2020decade}.
Its scope became more bounded: instead of modeling broad knowledge spaces, ontology was often used to organize the semantics of a particular domain, knowledge graph, database or operational setting.

    \textit{Construction.} In parallel, ontology construction became increasingly data-driven.
    Techniques such as ontology matching, schema induction and natural-language processing enabled concepts, entities and relations to be extracted semi-automatically from text and structured data.
    These methods gradually reduced the dependence on fully manual ontology engineering and supported the large-scale construction of domain ontologies and knowledge graphs.
\end{itemize}

Two broad trends emerge from this history.
First, the \emph{modeling ambition} of ontology gradually narrowed: from representing broad knowledge about the world, to describing the Web, then specific domains, knowledge graphs and operational data spaces.
Second, the \emph{construction process} became increasingly automated: from expert-driven manual modeling, to standardized and distributed engineering, and eventually to data-driven and LLM-assisted ontology construction.

\subsection{Ontology Returns with AI Agents}

The rise of LLM agents creates a new opportunity for ontology to return from a semantic layer for data and knowledge to a representation of the world itself.
This shift is enabled by three converging developments.

\begin{itemize}
    \item {\bf Demand side: Demand for explicit world representation.} Unlike conventional language models, agents must operate in external environments by accessing data and knowledge, invoking tools, manipulating objects and executing actions.
    To act reliably, an agent needs an explicit representation of what exists in its environment, what actions are available, what constraints apply and where the boundary of its accessible world lies.
    These requirements closely match the representational strengths of ontology, which is designed to explicitly describe entities, relations, categories and constraints within a domain.
    The rise of agents therefore creates a renewed demand for ontology, not merely as a semantic layer for data and knowledge, but as a structured representation of the environment in which an agent acts.

    \item {\bf Scenario side: Specialization makes the world smaller.} As agents become more widely deployed, they are increasingly specialized for particular tasks and domains.
    A general-purpose ontology of the entire real world would be prohibitively large and difficult to maintain, but a specialized agent typically operates within a much smaller and more bounded environment.
    This substantially reduces the scale and difficulty of ontology modeling.

    \item {\bf Technology side: LLMs enable automated ontology construction.} Earlier ontology engineering relied heavily on domain experts to manually define concepts, relations and constraints.
    LLMs provide new capabilities for extracting and organizing such structures from natural-language documents, database schemas, APIs and interaction traces, thereby lowering the cost of constructing and updating ontologies.
\end{itemize}

Compared with earlier stages of ontology development, the agent era changes the balance between ambition and feasibility.
Symbolic AI sought broad knowledge representations but relied heavily on manual construction; the Semantic Web extended ontology to the scale of distributed Web information but still faced substantial engineering and maintenance costs; and knowledge graphs improved scalability by narrowing the scope towards domains and data systems, often treating ontology primarily as a semantic layer.
LLM agents create a different setting.
They renew the need for an explicit representation of the external world, specialization limits that world to a tractable operational scope, and LLMs make its construction increasingly automatable.
Ontology can therefore expand again from organizing knowledge and data to explicitly modeling the bounded world in which an agent acts.

\section{Ontology as a World Model}
\label{sec:owm}

In this section, we present the central argument of this paper: {\em ontology can move beyond its roles in knowledge representation and semantic data organization, and return to its original ambition of explicitly describing the world -- this time, as a world model for agents.}

\subsection{Framework of the Ontology World Model}

An ontology world model can be viewed as a formal language for describing the world accessible to an agent.
Such a description needs to answer three fundamental questions: \textit{what elements exist in the world, how these elements can be organized and interact, and how their meanings should be interpreted}.
Following the basic organization of formal languages into {\em Vocabulary}, {\em Grammar}, and {\em Semantics}, we formulate an Ontology World Model (OWM) as
\begin{equation}
    \mathcal{O}=(\mathcal{V},\mathcal{G},\mathcal{M}),
\end{equation}
where $\mathcal{V}$ denotes the \textbf{World Vocabulary}, which defines the basic elements of the world; $\mathcal{G}$ denotes the \textbf{World Grammar}, which specifies how these elements may be related, composed, and constrained; and $\mathcal{M}$ denotes the \textbf{World Semantics}, which specifies the meanings and measurement conventions under which these elements and structures should be interpreted.

For example, consider the world of a travel-planning agent.
Its {\em World Vocabulary} may include entities such as travelers, flights, hotels, and cities, their attributes such as departure time, location, and price, and actions such as booking or cancellation.
Its {\em World Grammar} specifies how these elements may be related and composed -- for example, a flight connects two cities, a traveler books a flight, and an itinerary consists of temporally compatible flights and hotels subject to budget and travel-policy constraints.
Its {\em World Semantics} further specifies how concepts and metrics are interpreted, such as what constitutes a ``direct flight'', how ``total travel cost'' is calculated, or whether hotel prices include taxes and service charges.
Together, the three layers provide a structured language for describing the world in which the agent plans and acts.

It is worth noting that the World Vocabulary, World Grammar, and World Semantics describe the world at the conceptual level rather than enumerating all concrete instances.
Therefore, the ontology world model for the travel-planning agent can be represented in the following form:
\begin{equation}
\begin{aligned}
\text{\textbf{World Vocabulary}:}\quad
& \text{Traveler, Flight, Hotel, City, booking, price},\\
\text{\textbf{World Grammar}:}\quad
& \text{relations, itinerary schemas, temporal/budget constraints},\\
\text{\textbf{World Semantics}:}\quad
& \text{direct flight, total travel cost, price definitions}.
\end{aligned}
\end{equation}
A practical ontology world model would contain substantially richer and more detailed definitions, but it would not enumerate every concrete city, hotel, flight, or other resource in the environment.
This is a deliberate design choice.
Exhaustive resource listing would collapse the ontology world model back into context injection and quickly exhaust the context window.
The ontology world model therefore captures the world intensionally, while concrete resources are linked and retrieved only when needed.

To make the ontology world model operational for an agent, each relevant ontology element therefore needs to be grounded to the corresponding resource in the external environment.
We denote this grounding relation as
\begin{equation}
\mathcal{L}: x \mapsto r_x,
\end{equation}
where $x$ is an ontology element and $r_x$ is the concrete resource through which that element is instantiated, accessed, observed, or operated.
Such resources may include database objects, files, APIs, services, tools, knowledge bases, or other externally accessible resources.
In this sense, the ontology world model consists not only of a conceptual description of the world, but also of explicit links that connect this description to the concrete resources on which the agent can act.

\subsection{World Vocabulary}

The World Vocabulary defines the basic elements that may exist in the world accessible to an agent.
Analogous to the vocabulary of a language, it specifies the primitive concepts through which the world can be described, without enumerating their concrete instances.
We define the World Vocabulary as
\begin{equation}
\mathcal{V}=(\mathcal{C},\mathcal{P},\mathcal{A}),
\end{equation}
where $\mathcal{C}$ denotes the set of \textbf{Concepts}, $\mathcal{P}$ denotes the set of \textbf{Properties}, and $\mathcal{A}$ denotes the set of \textbf{Actions}.

\paratitle{\bf Concepts.} Concepts define what kinds of things may exist in the agent-accessible world.
A concept represents a category of objects that share a common meaning and structure.
For example, in a travel-planning world, \texttt{Traveler}, \texttt{Flight}, \texttt{Hotel}, and \texttt{City} are concepts.
Their concrete instances are not enumerated in the World Vocabulary, but are grounded to external resources when needed.

\paratitle{\bf Properties.} Properties define how a concept can be described.
For each concept $c \in \mathcal{C}$, we associate a set of properties
    \begin{equation}
    \mathcal{P}(c)=\{p_1,p_2,\ldots,p_n\}.
    \end{equation}

  Each property is defined by
    \begin{equation}
    p=(name,type),
    \end{equation}
  where $name$ identifies the property and $type$ specifies its data type or the concept to which it refers.
  For example, \texttt{Flight} may contain properties such as \texttt{departureTime: Time}, \texttt{price: Real}, and \texttt{destination: City}.
  Property definitions specify the structure of the information associated with a concept, while concrete values are obtained from grounded instances.

\paratitle{\bf Actions.} Actions define what operations can be performed on or through a concept.
For each concept $c$, we denote its actions as
\begin{equation}
\mathcal{A}(c)=\{a_1,a_2,\ldots,a_m\}.
\end{equation}
Each action is defined by its name, input signature, and output signature:
\begin{equation}
a=(name,\mathcal{I}_a,\mathcal{O}_a),
\end{equation}
where
\begin{equation}
\mathcal{I}_a=\{(n_i,t_i)\}_{i=1}^{k}
\end{equation}
defines the input parameters, with $n_i$ denoting the parameter name and $t_i$ its type, and $\mathcal{O}_a$ specifies the type of the returned result.
For example,
\begin{equation}
\texttt{book}:
(\texttt{traveler}:\texttt{Traveler},
\texttt{flight}:\texttt{Flight})
\rightarrow
\texttt{BookingConfirmation}.
\end{equation}

The World Vocabulary therefore provides a conceptual inventory of the agent's world: concepts specify what kinds of objects may exist, properties specify how they can be described, and actions specify how they can be acted upon.
Concrete instances and their current values are obtained through the resource grounding defined in the previous section.

\subsection{World Grammar}
\label{sec:owm_grammar}

The World Grammar defines how the elements in the World Vocabulary can be related, organized, and changed.
While the World Vocabulary specifies the basic concepts, properties, and actions of the world, the World Grammar specifies the rules that govern valid world structures and state changes.
We define the World Grammar as
\begin{equation}
\mathcal{G}=(\mathcal{R},\mathcal{S},\mathcal{T},\mathcal{C}),
\end{equation}
where $\mathcal{R}$ denotes the set of \textbf{Relations}, $\mathcal{S}$ denotes the set of \textbf{Schemas}, $\mathcal{T}$ denotes the set of \textbf{Transitions}, and $\mathcal{C}$ denotes the set of \textbf{Constraints}.

\paratitle{\bf Relations.}Relations define how concepts or their instances are connected.
A relation $r\in\mathcal{R}$ can be represented as
\begin{equation}
    r=(name,domain,range,\mathcal{P}(r)),
\end{equation}
where $domain$ and $range$ specify the concepts that may participate in the relation, and $\mathcal{P}(r)$ denotes the set of properties associated with the relation.
For example,
\begin{equation}
    \texttt{locatedIn}:
    \texttt{Hotel}
    \rightarrow
    \texttt{City}
\end{equation}
defines the relation between a hotel and the city in which it is located.
The relation may further contain properties such as \texttt{distanceToCenter} or \texttt{district}, which describe the relation itself rather than either participating concept.

\paratitle{\bf Schemas.} Schemas define valid structural configurations of the world.
A schema specifies how multiple concepts and relations can be organized into a coherent structure.
A schema $s\in\mathcal{S}$ can be represented as
\begin{equation}
    s=(\mathcal{C}_s,\mathcal{R}_s),
\end{equation}
where $\mathcal{C}_s$ denotes the participating concepts and $\mathcal{R}_s$ denotes the relations among them.
For example, a simple travel-itinerary schema can be defined as
\begin{equation}
\mathcal{C}_{iti}
=
\{
\texttt{Traveler},
\texttt{Flight},
\texttt{Hotel},
\texttt{City}
\},
\end{equation}
with
\begin{equation}
\mathcal{R}_{iti}
=
\{
\texttt{departsFrom}(\texttt{Flight},\texttt{City}),
\texttt{arrivesAt}(\texttt{Flight},\texttt{City}),
\texttt{locatedIn}(\texttt{Hotel},\texttt{City})
\}.
\end{equation}
The schema therefore specifies the structural pattern of a travel itinerary without describing any particular traveler, flight, hotel, or city instance.

\paratitle{\bf Transitions.} Transitions define how the state of the world can change through the execution of actions.
For an action $a\in\mathcal{A}$, its transition can be represented as
\begin{equation}
    t_a=(a,\mathrm{Pre}_a,\mathrm{Eff}_a),
\end{equation}
where $\mathrm{Pre}_a$ specifies the conditions that must hold before $a$ can be executed, and $\mathrm{Eff}_a$ specifies the changes produced by its execution.
For example, the action
\begin{equation}
    \texttt{book}:
    (\texttt{traveler}:\texttt{Traveler},
     \texttt{flight}:\texttt{Flight})
    \rightarrow
    \texttt{BookingConfirmation}
\end{equation}
may have the transition
\begin{equation}
    \mathrm{Pre}_{book}:
    \texttt{flight.status}=\texttt{available},
\end{equation}
\begin{equation}
    \mathrm{Eff}_{book}:
    \texttt{traveler.hasBooking}=\texttt{true}.
\end{equation}

Individual transitions can be composed into {\em trajectories} of actions.
An action trajectory can be formally represented as
\begin{equation}
    \tau=
    (s_0,a_1,s_1,a_2,\ldots,a_n,s_n),
\end{equation}
where $s_i$ denotes a world state and $a_i$ denotes an action whose execution transforms $s_{i-1}$ into $s_i$.
A valid trajectory must satisfy
\begin{equation}
    s_{i-1}\models \mathrm{Pre}_{a_i},
    \qquad
    s_i=\mathrm{Eff}_{a_i}(s_{i-1}),
\end{equation}
for each $i=1,\ldots,n$.
More generally, multiple alternative trajectories can be organized as a directed graph
\begin{equation}
    \mathcal{H}_{\tau}=(\mathcal{S}_{\tau},\mathcal{E}_{\tau}),
\end{equation}
where each node $s\in\mathcal{S}_{\tau}$ represents a possible world state and each directed edge
\begin{equation}
    s_i \xrightarrow{a} s_j
\end{equation}
represents a valid state transition induced by action $a$.
A sequence corresponds to a single path in $\mathcal{H}_{\tau}$, while a tree represents branching alternatives during planning.

These trajectories can be obtained in two ways.
Frequently used or validated trajectories may be stored in advance for direct reuse.
Alternatively, an agent may derive new trajectories at runtime by composing actions according to the preconditions and effects specified by the Transitions.
In this sense, Transitions provide the local rules from which larger action trajectories can be constructed.

\paratitle{\bf Constraints.} Constraints are the most complex component of the World Grammar.
They specify the content of a rule, its scope of application, the condition under which it becomes active, its priority relative to other constraints, and the consequence of its violation.
Therefore, a general constraint can be represented as
\begin{equation}
    k=(rule,scope,condition,priority,consequence),
\end{equation}
where each component specifies a different aspect of the constraint:
\begin{itemize}
    \item \textbf{Rule.} The rule specifies the content of the constraint.
    A rule may be \textit{hard} or \textit{soft}.
    Hard constraints can be expressed as explicit logical or numerical conditions, for example,
            \begin{equation}
                \texttt{price}>0.
            \end{equation}
        Soft constraints are used when a requirement is qualitative, context-dependent.
        Since the ontology world model is designed for LLM agents, such constraints can be expressed directly in natural language.
        For example,
            \begin{quote}
            Prefer flights with shorter layovers when the price difference is small.
            \end{quote}
        Hard constraints define admissibility, while soft constraints provide contextual guidance for reasoning and planning.

    \item \textbf{Scope.} The scope specifies the world elements to which the constraint applies.
    A constraint may apply locally to a property, relation, schema, or transition, or globally to a configuration involving multiple elements.

    \item \textbf{Condition.} The condition specifies when the constraint becomes active.
    It may be represented formally as a Boolean expression over the current world state, using predicates, logical operators, and comparison operators.
    In such case, a conditional constraint can therefore be written as
        \begin{equation}
            condition \Rightarrow rule.
        \end{equation}
        For example, a formal condition may be
        \begin{equation}
            \texttt{trip.type}=\texttt{international}
            \Rightarrow
            \texttt{passportRequired},
        \end{equation}
        A condition can also be expressed in natural language when the triggering context is qualitative or difficult to formalize precisely.
        In such cases, the LLM determines whether the condition is satisfied based on the current context.
        A qualitative condition can be stated as:
        \begin{quote}
            When the travel schedule is relatively flexible, prefer options with lower total cost.
        \end{quote}

        \item \textbf{Priority.} The priority specifies how competing constraints should be ordered or balanced.
        For hard priorities, we define a precedence relation
            \begin{equation}
                k_i \succ_h k_j,
            \end{equation}
            indicating that constraint $k_i$ must take precedence over $k_j$ when they conflict.
            Soft priorities may instead depend on the current context.
            We define a contextual priority function
            \begin{equation}
                w(k \mid s,g)\in\mathbb{R},
            \end{equation}
           where $s$ denotes the current world state and $g$ denotes the current task or goal.
           Given two competing constraints $k_i$ and $k_j$,
            \begin{equation}
                w(k_i\mid s,g)>w(k_j\mid s,g)
            \end{equation}
           indicates that $k_i$ should be preferred under the current context.
           The value of $w$ may be explicitly specified or qualitatively inferred by the LLM.

        \item \textbf{Consequence.} The consequence specifies the system response triggered by a constraint violation.
        We define a consequence function as
            \begin{equation}
                \chi(k,s,g)\rightarrow y,
            \end{equation}
            where $k$ denotes the violated constraint, $s$ denotes the current world state, $g$ denotes the current task or goal, and $y$ denotes the resulting consequence.
            The consequence may depend on both the violated constraint and the current context.
            It may prohibit an action, assign a penalty, generate a warning, request additional information, trigger an alternative action, or invoke a recovery procedure.
            Responses such as \texttt{deny}, \texttt{penalize}, and \texttt{warn} are examples rather than an exhaustive set.
\end{itemize}
In summary, a constraint specifies \textit{what} rule applies, \textit{where} it applies, \textit{when} it becomes active, \textit{which} rule takes precedence, and \textit{what consequence follows from its violation}:
\begin{equation}
\text{Constraint}
=
\text{what}
+
\text{where}
+
\text{when}
+
\text{which first}
+
\text{what follows}.
\end{equation}

The World Grammar therefore specifies both how the world is structured and how it may evolve.
Relations and Schemas describe valid world structures, while Transitions describe possible state changes and Constraints regulate the conditions under which those structures and changes are valid.

\subsection{World Semantics}

The World Semantics specifies how the elements and structures defined in the World Vocabulary and World Grammar should be interpreted.
It provides explicit meanings for ontology elements and defines the measurement conventions used by the agent.
We define
\begin{equation}
\mathcal{M}=(\mathcal{D},\mathcal{Q}),
\end{equation}
where $\mathcal{D}$ denotes the set of \textbf{Semantic Definitions} and $\mathcal{Q}$ denotes the set of \textbf{Metric Definitions}.

\paratitle{\bf Semantic Definitions.} Semantic Definitions assign explicit meanings to the terms and structures introduced in the World Vocabulary and World Grammar.
They explain what a vocabulary element refers to, what a grammatical structure expresses, and, when possible, provide a formal interpretation of that meaning.
A semantic definition may therefore be expressed in natural language or by a formal rule.
For an ontology element or grammatical structure $x$, we denote its semantic definition as
\begin{equation}
    d(x)=m_x,
\end{equation}
where $m_x$ specifies the intended interpretation of $x$.
For example, for a vocabulary element, the Semantic Definition of the concept \texttt{DirectFlight} can be given as: ``A flight that reaches its destination without an intermediate stop.''
For a grammatical structure, the Semantic Definition of the relation $    \texttt{locatedIn}: \texttt{Hotel}\rightarrow\texttt{City}$ can be given as: ``A hotel is geographically located within the corresponding city.''
When the meaning can be precisely specified, a Semantic Definition may also take a formal form.
For example, the concept \texttt{DirectFlight} can be defined as
\begin{equation}
    \texttt{DirectFlight}
    =
    \{f\in\texttt{Flight}\mid \texttt{numStops}(f)=0\}.
\end{equation}
Semantic Definitions therefore connect the symbols and structures of the ontology to their intended meanings in the modeled world.

\paratitle{\bf Metric Definitions.} Metric Definitions specify how quantitative concepts in the world are computed and how the resulting values should be interpreted.
Unlike Semantic Definitions, which explain the meanings of ontology terms and structures, Metric Definitions focus on measurable quantities whose values are derived from world information.
For a metric $q\in\mathcal{Q}$, we define its Metric Definition as
\begin{equation}
    \mathcal{D}(q)=\Big(f_q(\mathbf{x}),\,m_q\Big),
\end{equation}
where $\mathbf{x}$ denotes the world information required for computing the metric, $f_q$ specifies how the metric value is derived, and $m_q$ specifies how the metric should be interpreted in the modeled world.
The interpretation may include its measurement scope, unit, temporal convention, aggregation rule, or other domain-specific assumptions.
For example, the Metric Definition of \texttt{TotalTravelCost} can be written as
\begin{equation}
\begin{aligned}
    \mathcal{D}(\texttt{TotalTravelCost})
    = \Bigg(
    &\sum_i \texttt{FlightCost}_i
    + \sum_j \texttt{HotelCost}_j
    + \sum_k \texttt{ServiceFee}_k, \\
    &\text{``The total amount paid for a trip, including mandatory taxes} \\
    &\text{and service fees, expressed in the settlement currency.''}
    \Bigg).
\end{aligned}
\end{equation}
Metric Definitions therefore provide both the computational rule of a quantitative concept and the semantic convention under which its value should be interpreted.

\begin{figure}[h]
    \centering
    \includegraphics[width=0.9\linewidth]
        {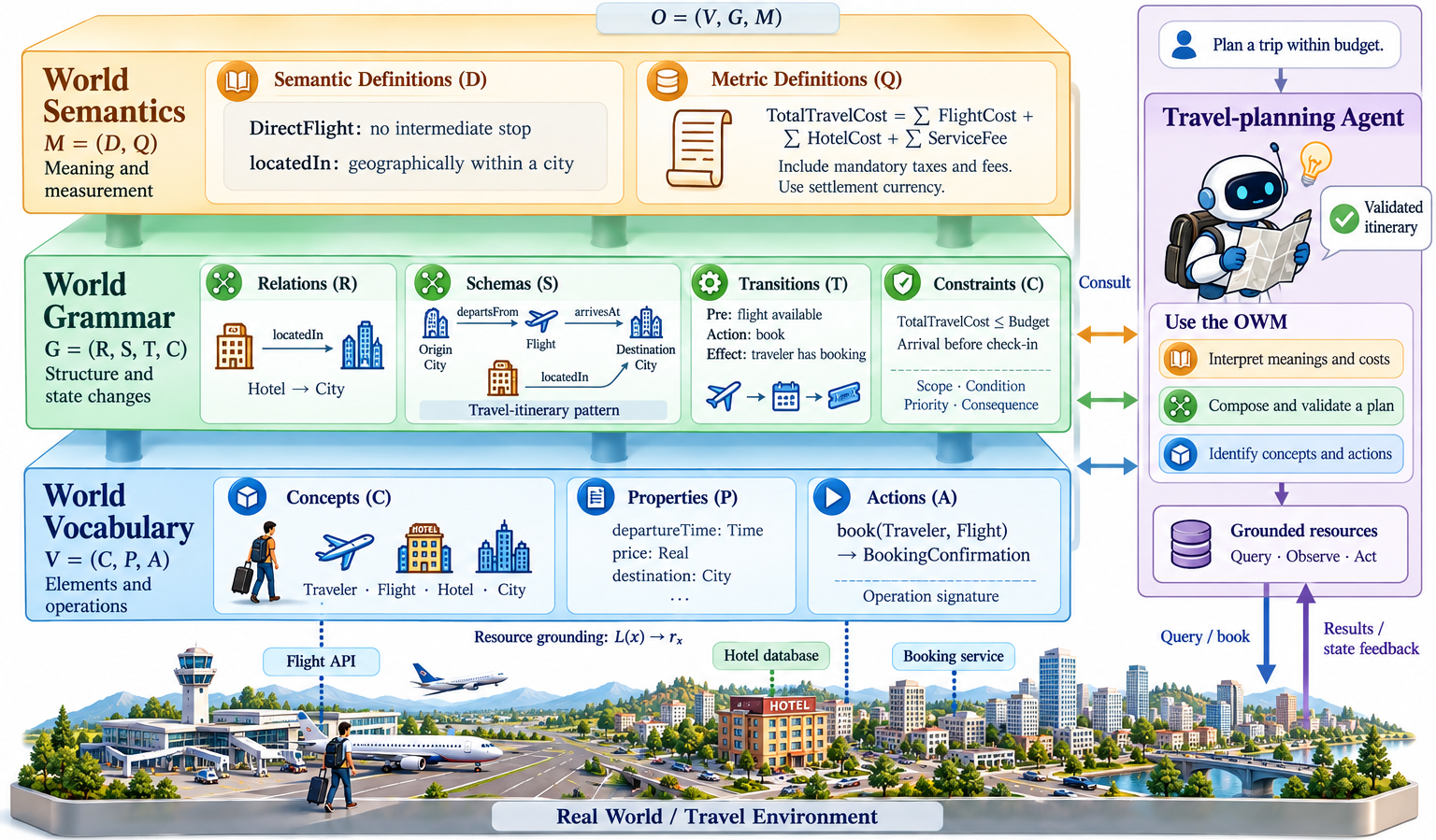}
    \caption{Three-layer architecture of the Ontology World Model
    illustrated through a travel-planning example.
    World Vocabulary defines concepts, properties, and actions;
    World Grammar specifies relations, schemas, transitions,
    and constraints; and World Semantics provides semantic
    and metric definitions. Resource grounding connects the
    conceptual model to the real environment, enabling the agent
    to query resources, execute actions, and receive state feedback.}
    \label{fig:owm-travel-architecture}
\end{figure}

\subsection{An Integrated World Description using OWM}

The OWM integrates World Vocabulary, World Grammar, and World Semantics into a coherent description of an agent-accessible world.
These layers specify what elements exist and what operations are available, how valid structures and state changes are formed, and how their meanings and measurements are interpreted.
Figure~\ref{fig:owm-travel-architecture} illustrates this integration through a travel-planning example: concepts and actions provide the building blocks of an itinerary, grammatical rules govern its composition and execution, and semantic definitions ensure consistent interpretation of terms and costs.
Resource grounding connects this conceptual description to concrete resources, enabling the agent to obtain current information, execute actions, and observe their outcomes.
Together, these components provide a reusable foundation for world understanding, reasoning, and interaction without exhaustively enumerating concrete instances.

\section{Agent with Ontology World Models}
\label{sec:owm_agent}

The Ontology World Model introduced in the previous section provides an abstract, instance-free description of the agent-accessible world.
It captures the structural and semantic organization of that world, but is not itself a concrete runtime environment.
To support actual interaction, the agent must instantiate and ground the OWM to the current world state and accessible resources during execution.

There are two ways to incorporate an OWM into an agent system.
A direct approach is to treat the OWM as an additional source of external information for an existing agent architecture, similar to retrieved context, tool descriptions, or other injected knowledge.
We refer to this lightweight integration as an \emph{OWM-augmented Agent}, \ie $\text{OWM-augmented Agent} = \text{Existing Agent} + \text{OWM module}$.

A stronger approach is to organize the agent architecture around the OWM itself, which we refer to as an \textbf{OWM-native Agent}.
In this architecture, the OWM is no longer treated as an auxiliary information source, but as the central abstraction of the world in which the agent operates.
The agent harness is responsible for realizing this abstraction at runtime by grounding OWM elements to concrete resources, instantiating the current world state, executing actions, and enforcing the corresponding operational constraints.
In this section, we introduce the overall architecture of the OWM-native Agent, followed by its major components and the interactions among them.

\subsection{Architecture of the OWM-native Agent}

An OWM-native Agent consists of five basic components: the LLM, the OWM, the agent harness, memory, and external resources.
Its overall architecture can be summarized as
\begin{equation}
    \text{OWM-native Agent}
    =
    \text{LLM}
    +
    \text{OWM}
    +
    \text{Harness}
    +
    \text{Memory}
    +
    \text{External Resources}.
\end{equation}
A useful way to understand the roles of these components is through an analogy with a computer system~\footnote{This analogy is conceptual rather than literal, but it highlights the complementary roles of world specification and runtime execution in an OWM-native Agent.}.
The LLM acts as a CPU.
The OWM plays a role analogous to the specification of an operating environment, while the harness provides its runtime realization.
Memory corresponds to working memory and persistent storage, and external resources are analogous to I/O devices and external services.

\begin{figure*}[t]
    \centering
    \includegraphics[width=0.8\textwidth]{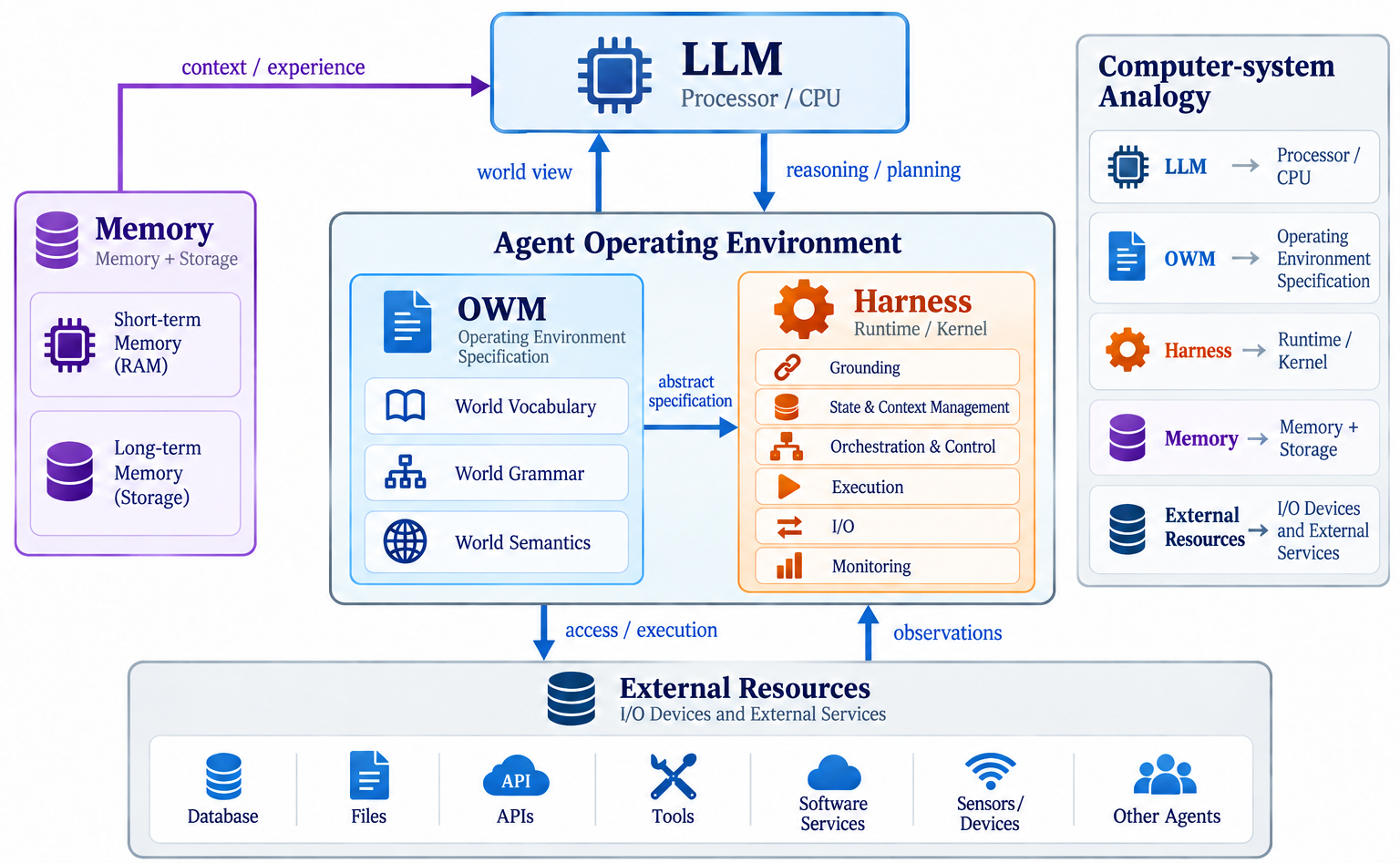}
    \caption{Architecture of the OWM-native Agent. The LLM serves as the reasoning engine; the OWM specifies the agent operating environment; the harness provides its runtime realization; memory preserves short- and long-term information; and external resources provide the concrete environment with which the agent interacts.}
    \label{fig:owm_native_agent_architecture}
\end{figure*}

\begin{table}[t]
\centering
\caption{A computer-system analogy for the major components of an OWM-native Agent.}
\label{tab:owm_agent_analogy}
\begin{tabular}{r p{7.2cm}}
\toprule
\textbf{OWM-native Agent} & \textbf{Computer System Analogy} \\
\midrule
LLM                & Processor / CPU \\
OWM                & Operating Environment Specification \\
Harness            & Runtime / Kernel \\
Memory             & Memory + Storage \\
External Resources & I/O Devices and External Services \\
\bottomrule
\end{tabular}
\end{table}

\paratitle{\bf LLM.} The LLM serves as the general-purpose reasoning engine of the agent.
It interprets tasks, performs reasoning and planning, and determines the actions required to accomplish a goal.
Similar to a processor, the LLM provides general computational capability, while relying on the OWM to describe the world in which such reasoning takes place and on the harness to realize the resulting decisions.

\paratitle{\bf OWM and Harness.} The OWM and harness jointly form the operating environment of the agent.
The OWM provides an abstract and instance-free description of the agent-accessible world.
It defines the structures and operations that may exist in the world, but does not itself contain their concrete runtime instances.
The harness provides the runtime mechanism that turns this abstract description into an operational environment.
At runtime, it grounds OWM elements to concrete resources, instantiates and maintains the current world state, executes actions, and enforces the constraints specified by the OWM.
In this sense, the OWM defines the world declaratively, while the harness realizes and manages it dynamically at runtime.

\paratitle{\bf Memory.} Memory preserves information generated and accumulated during agent operation, and can be broadly divided into short-term and long-term memory.
Short-term memory maintains task-relevant information within the current interaction, such as recent observations, intermediate results, and execution context.
It is analogous to RAM in a computer system, providing temporary working information for ongoing reasoning and execution.
Long-term memory retains information across tasks and interactions, such as historical experiences, execution traces, learned preferences, and reusable knowledge.
It is analogous to persistent storage, preserving information that can be retrieved and reused in future interactions.
In this sense, short-term memory supports the continuity of current execution, while long-term memory provides persistence across time.

\paratitle{\bf External Resources.} External resources constitute the concrete environment with which the agent interacts.
They may include databases, files, APIs, tools, software services, sensors, devices, and even other agents.
These resources provide the actual instances and executable capabilities to which the abstract elements of the OWM are grounded.
The OWM maintains structured descriptions of such resources together with the links through which they can be accessed.
At runtime, the harness follows these links to locate and connect to the corresponding resources, and uses the descriptions provided by the OWM to determine how they should be accessed and operated.
Through this mechanism, the agent can observe, invoke, and interact with heterogeneous external resources in a unified manner.

\subsection{Harness for OWM}

The OWM provides an abstract, instance-free specification of the agent-accessible world.
To make this specification operational, the harness instantiates and grounds OWM elements to the current environment at runtime.
Compared with conventional agents, the key distinction of an OWM-native Agent is that its runtime functions are organized around a shared world model, rather than around isolated tools, prompts, or workflow-specific states.
We organize the OWM-oriented harness into six major functions:

\begin{equation}
\begin{aligned}
    \mathsf{Harness}
    ={}&
    \mathsf{Grounding}
    +
    \mathsf{State\ \&\ Context\ Management}
    +
    \mathsf{Orchestration\ \&\ Control}
    \\
    &\quad+
    \mathsf{Execution}
    +
    \mathsf{I/O}
    +
    \mathsf{Monitoring}.
\end{aligned}
\end{equation}

\paratitle{\bf Grounding.} Grounding connects abstract OWM elements to concrete resources in the external environment.
As introduced in the previous section, an ontology element $x$ can be associated with an external resource $r_x$ through the grounding relation
\begin{equation}
    \mathcal{L}:x\mapsto r_x.
\end{equation}
At runtime, the harness follows these links to resolve the resources corresponding to relevant OWM elements.
For example,
\begin{equation}
    \texttt{Flight}
    \mapsto
    \texttt{FlightDatabase},
    \qquad
    \texttt{bookFlight}
    \mapsto
    \texttt{BookingAPI}.
\end{equation}
The OWM specifies the abstract meaning and structure of these elements, while grounding identifies their concrete realizations in the current environment.

\paratitle{\bf State \& Context Management.} State management maintains the current instantiation of the world described by the OWM.
Once relevant resources are grounded, the harness retrieves concrete objects and their current values to construct the runtime state.
For example, while the OWM defines the concept \texttt{Flight} and its property \texttt{status}, the runtime state may contain
\begin{equation}
    \texttt{CA1234.status}
    =
    \texttt{available}.
\end{equation}
The OWM therefore specifies what the world can contain and how it can be structured, whereas the runtime state represents its current configuration.
As the environment changes, the harness updates this state accordingly.

Context management further selects the subset of the grounded world that is relevant to the current task and exposes it to the LLM.
The context seen by the LLM is therefore not the world model itself, but a task-specific runtime view generated from the OWM and the current state.

\paratitle{\bf Orchestration \& Control.} Orchestration and control constitute the core mechanism through which the agent completes a user task.
Given a user instruction, the harness interprets the task goal and invokes the reasoning capability of the LLM to construct an executable plan over the Actions and Transitions defined in the OWM.
Rather than generating an unconstrained sequence of operations, the LLM reasons within the structured action space provided by the OWM, composing actions according to their transition rules, preconditions, effects, and constraints.

Formally, given a user instruction $g$ and the current runtime state $\mathcal{S}_t$, the harness guides the LLM to construct a feasible trajectory
\begin{equation}
    \tau_g
    =
    (a_1,a_2,\ldots,a_n),
\end{equation}
such that the composed actions drive the runtime state toward a state satisfying the task goal.
The feasibility of the trajectory is determined by the Transitions and Constraints defined in the World Grammar.
For each action $a_i$, its transition rule
\begin{equation}
    t_{a_i}
    =
    (a_i,\mathrm{Pre}_{a_i},\mathrm{Eff}_{a_i})
\end{equation}
specifies when the action can be executed and how it changes the world state.

For example, suppose the user instructs the agent to ``book a trip from Beijing to Tokyo next Monday under a given budget.''
The harness first interprets the instruction as a task goal and asks the LLM to reason over the Actions and Transitions defined in the OWM.
The LLM may construct a trajectory such as
\begin{equation}
    \texttt{SearchFlight}
    \rightarrow
    \texttt{SelectFlight}
    \rightarrow
    \texttt{BookFlight}
    \rightarrow
    \texttt{SearchHotel}
    \rightarrow
    \texttt{BookHotel}.
\end{equation}
Each step is checked against the corresponding preconditions, effects, and constraints in the OWM.
For instance, \texttt{BookFlight} can only be executed when the selected flight is available and the resulting itinerary satisfies the budget constraint.
If an action fails or the environment changes, the harness invokes the LLM to revise the trajectory and continue execution.
In this way, orchestration and control transform a high-level user instruction into a valid and adaptive execution process grounded in the OWM.

Orchestration and control therefore connect user intent, LLM reasoning, and OWM-defined action dynamics into a unified task-execution process.
The LLM provides the reasoning capability required to synthesize or select an appropriate trajectory, while the OWM provides the structured action space and transition rules that constrain this reasoning.
During execution, the harness coordinates dependencies among actions, enforces constraints and priorities, and performs branching, retry, recovery, or replanning when the environment deviates from the expected trajectory.

\paratitle{\bf Execution.} Execution turns an abstract OWM Action into a concrete runtime operation.
For example, the OWM may define
\begin{equation}
    \texttt{bookFlight}:
    (\texttt{Traveler},\texttt{Flight})
    \rightarrow
    \texttt{BookingConfirmation},
\end{equation}
which describes an action type rather than a particular invocation.
At runtime, the harness binds the action to concrete instances,
\begin{equation}
    \texttt{bookFlight}
    (\texttt{Alice},\texttt{CA1234}),
\end{equation}
and invokes the grounded resource corresponding to that action.

If an instantiated action $\alpha_t$ is executed in runtime state $\mathcal{S}_t$, its execution produces a state transition
\begin{equation}
    \mathcal{S}_t
    \xrightarrow{\alpha_t}
    \mathcal{S}_{t+1}.
\end{equation}
Execution therefore provides the operational realization of the Actions and Transitions specified abstractly in the OWM.

\paratitle{\bf I/O.} I/O mediates communication between the harness and external resources.
It handles data retrieval, API and tool invocation, message exchange, sensor input, and outputs to digital or physical environments.
Standardized interfaces such as APIs or MCP can be used at this layer to connect heterogeneous resources to the agent runtime.
Through I/O, observations from the external environment are incorporated into the runtime state, while actions selected by the agent are translated into concrete operations on external resources.

\paratitle{\bf Monitoring.} Monitoring tracks the runtime behavior of the agent and evaluates whether execution proceeds as expected.
Let $\hat{s}_{t+1}$ denote the state predicted by the current transition, and let $s_{t+1}$ denote the state observed after execution.
We define a monitoring function
\begin{equation}
    m(\hat{s}_{t+1},s_{t+1}) \rightarrow \delta_t,
\end{equation}
where $\delta_t$ represents the deviation between the expected and observed runtime outcomes.
If $\delta_t$ remains within an acceptable range, the harness continues along the current trajectory; otherwise, it may update the runtime state and trigger recovery or replanning.

For example, suppose the planned trajectory contains the action \texttt{bookFlight}.
According to the OWM transition rule, a successful execution is expected to produce
\begin{equation}
    \hat{s}_{t+1}:
    \texttt{traveler.hasBooking}=\texttt{true}.
\end{equation}
If the booking API instead returns a failure because the flight has become unavailable, the observed state differs from the expected state.
Monitoring detects this deviation and feeds it back to orchestration and control, which may select an alternative flight or revise the remaining trajectory.

\subsection{OWM-grounded Execution Process}

The functions of the harness operate together as a continuous execution process grounded in the OWM.
Given a user instruction, the agent proceeds through the following stages:
\begin{itemize}
    \item \textbf{Grounding and Runtime Instantiation.} The harness first identifies the OWM elements relevant to the current task and grounds them to concrete external resources.
    Based on the grounded resources, it instantiates the current runtime state and constructs the task-relevant context for the LLM.

    \item \textbf{Task-level Orchestration.} Given the user goal and the current runtime state, the harness invokes the reasoning capability of the LLM to construct a feasible high-level trajectory over the Actions and Transitions defined in the OWM.
    This trajectory provides the overall execution plan for completing the task.

    \item \textbf{Step-level Execution.} During execution, the harness selects and instantiates the next action according to the current state.
    It checks the corresponding transition conditions and constraints, invokes the grounded external resource through the I/O layer, and executes the resulting operation.

    \item \textbf{Monitoring and State Update.} After each action, the harness observes the execution result and compares it with the expected transition outcome.
    The runtime state is then updated according to the observed environment, and relevant execution information may be retained in memory.

    \item \textbf{Adaptation and Replanning.} If execution proceeds as expected, the harness continues along the current trajectory.
    When the environment changes, an action fails, or the planned trajectory becomes infeasible, the monitoring result is fed back to orchestration and control.
    The harness may locally adjust the next action or invoke the LLM to revise the remaining trajectory.

\end{itemize}

The overall process can be summarized as
\begin{equation}
\begin{aligned}
    \mathsf{Goal}
    &\rightarrow
    \mathsf{Grounding}
    \rightarrow
    \mathsf{State/Context}
    \rightarrow
    \mathsf{Trajectory\ Planning}
    \\
    &\rightarrow
    \left[
    \mathsf{Action\ Selection}
    \rightarrow
    \mathsf{Execution}
    \rightarrow
    \mathsf{Monitoring}
    \rightarrow
    \mathsf{State\ Update}
    \right]^{*}
    \rightarrow
    \mathsf{Goal\ Completion}.
\end{aligned}
\end{equation}

\begin{figure*}[t]
    \centering
    \includegraphics[width=0.95\textwidth]{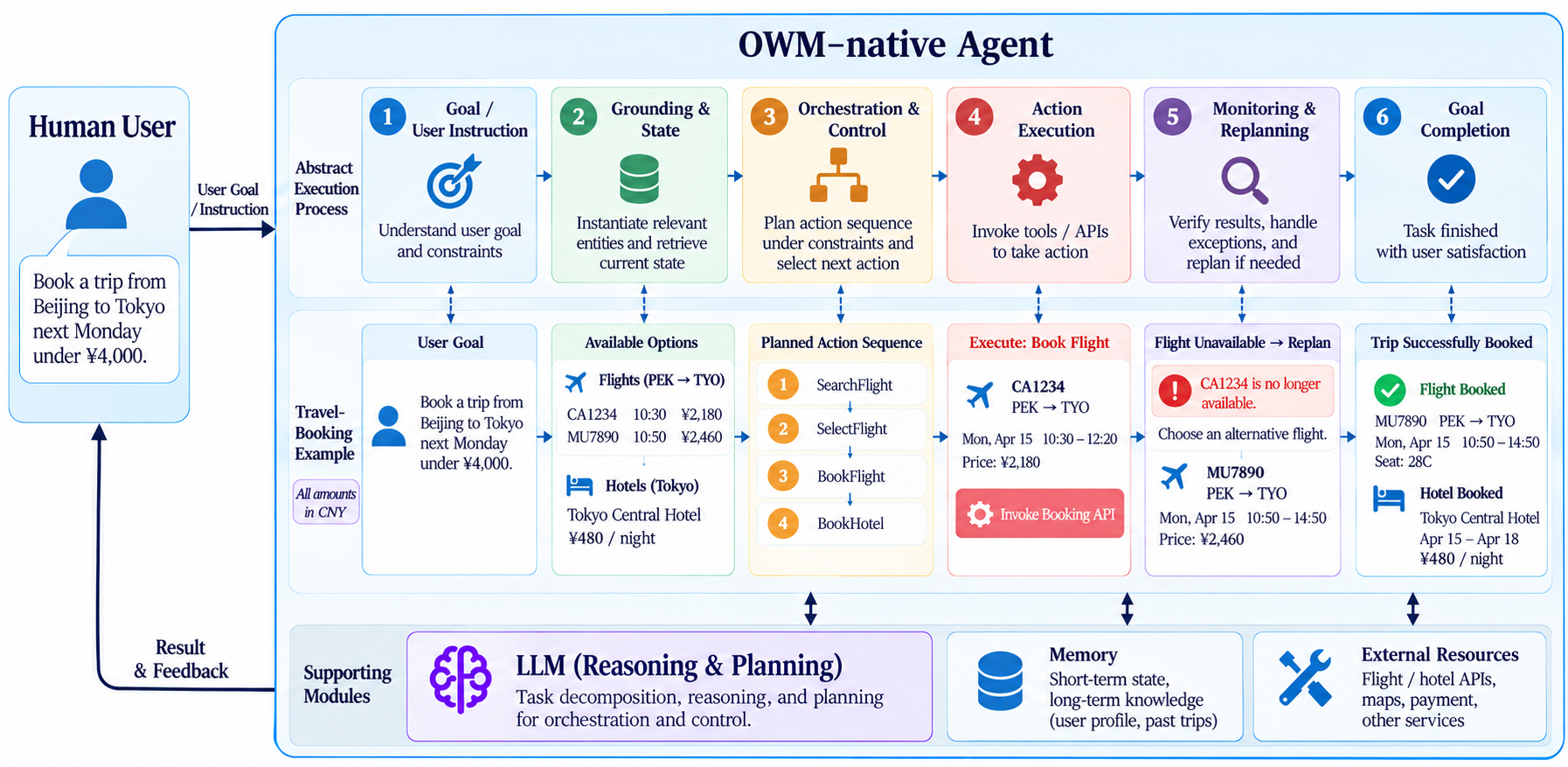}
    \caption{OWM-grounded execution process of an OWM-native Agent. The agent transforms a user instruction into a grounded runtime state, performs orchestration and control with LLM reasoning, executes actions through external resources, and continuously monitors and replans until the task is completed.}
    \label{fig:owm_native_execution}
\end{figure*}

As shown in Fig.~\ref{fig:owm_native_execution}, the OWM-native Agent completes a user task through a continuous process of grounding, orchestration, execution, monitoring, and replanning.
This process is hierarchical rather than purely sequential.
The harness first constructs a global trajectory toward the task goal and then adapts locally during execution according to runtime feedback.
The OWM provides the common structure for the entire process: the World Vocabulary defines what can be instantiated and acted upon, the World Grammar constrains valid trajectories and state transitions, and the World Semantics determines how grounded elements and quantities should be interpreted.

\begin{figure*}[t]
    \centering
    \includegraphics[width=0.65\textwidth]{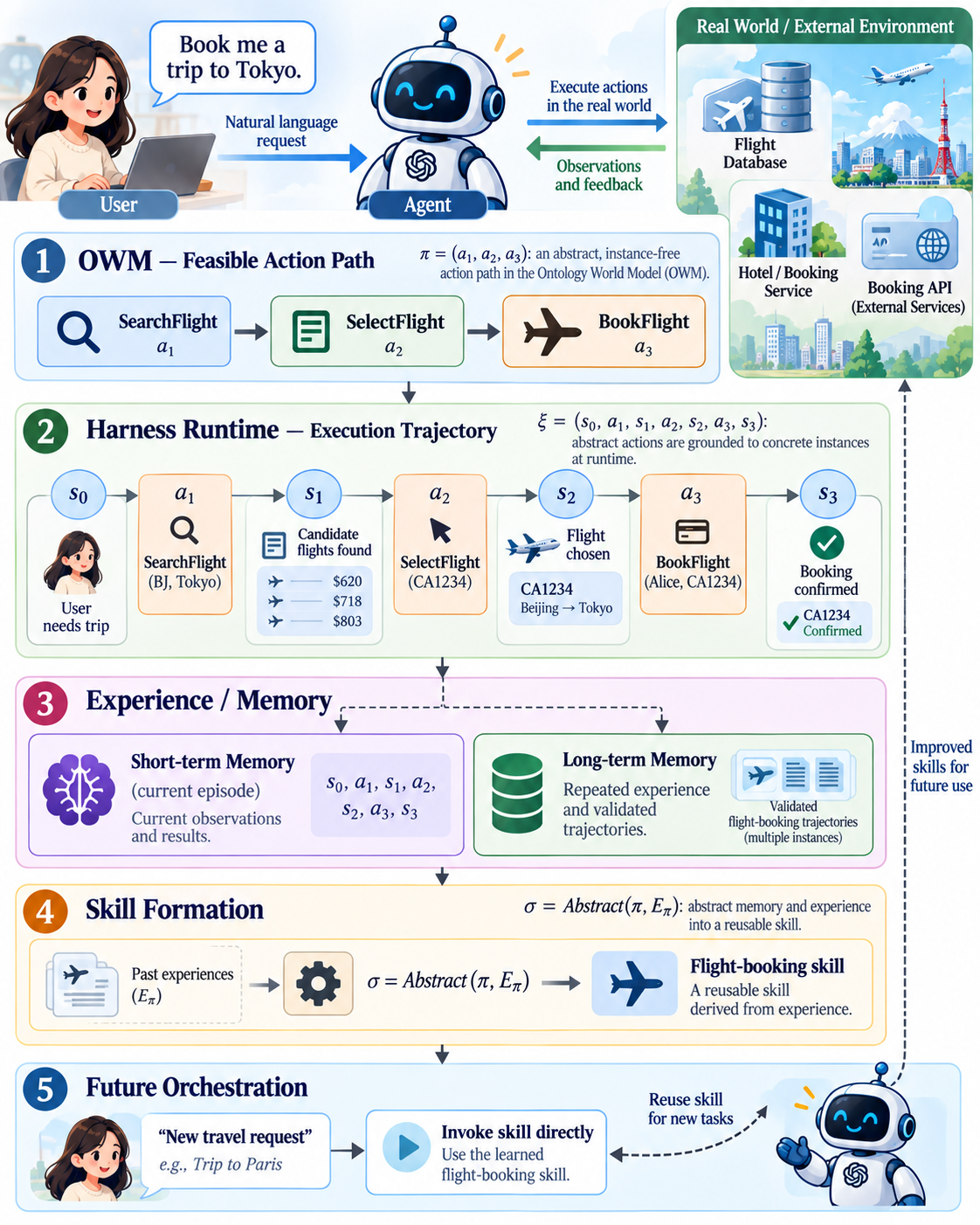}
    \caption{From feasible action paths to reusable skills in an OWM-native Agent.
    The OWM defines abstract feasible action paths, which are grounded and instantiated by the harness as execution trajectories in the real world.
    Runtime experience is accumulated in short-term and long-term memory and further abstracted into reusable skills, which can support future orchestration and execution.}
    \label{fig:owm_memory_skill}
\end{figure*}

\subsection{Memory and Experience: From Paths and Trajectories to Skills}
\label{sec:owm_paths}

\paratitle{\bf Feasible Action Paths.} The OWM defines possible behaviors at the abstract level.
Given a task goal, the harness and LLM can compose the Actions and Transitions defined in the OWM into a {\em feasible action path}.
Such a path specifies a sequence of abstract Actions that is permitted by the corresponding transition rules and constraints, but does not yet represent a concrete runtime execution.
We denote a feasible action path as
\begin{equation}
    \pi = (a_1,a_2,\ldots,a_n),
\end{equation}
where each $a_i$ is an Action defined in the OWM.
A feasible action path must satisfy the preconditions, transition rules, and constraints associated with the composed Actions.
It therefore represents a valid behavioral possibility in the abstract world described by the OWM.

\paratitle{\bf Execution Trajectories.} At runtime, the harness grounds the Actions in $\pi$ to concrete resources and binds their parameters to actual world instances.
The resulting execution produces an execution trajectory,
\begin{equation}
    \xi =
    (s_0,\alpha_1,o_1,s_1,\ldots,\alpha_n,o_n,s_n),
\end{equation}
where $s_i$ denotes the observed runtime state, $\alpha_i$ is the instantiated form of abstract Action $a_i$, and $o_i$ is the corresponding execution outcome.
An execution trajectory is therefore the concrete realization of a feasible action path in a particular runtime environment.

\paratitle{\bf Experience and Memory.} Execution trajectories provide the primary source of operational experience for the agent.
During execution, the agent observes which Actions succeed, how the environment responds, where deviations occur, and how the original action path must be adapted.
Such information can be retained in memory and reused in later tasks.

Short-term memory preserves information needed for the current execution, while long-term memory accumulates experience across tasks.
We denote the experience extracted from an execution trajectory $\xi$ as
\begin{equation}
    e = \mathsf{Extract}(\xi),
\end{equation}
and the accumulated experience associated with related tasks or action paths as
\begin{equation}
    \mathcal{E} = \{e_1,e_2,\ldots,e_m\}.
\end{equation}
Experience therefore provides an empirical layer on top of the structural knowledge encoded in the OWM.
The OWM specifies which behaviors are possible, while memory records how those behaviors actually perform in concrete environments.

\paratitle{\bf From Experience to Skills.} Repeatedly successful execution trajectories can be further abstracted into reusable skills.
A skill represents a reusable behavioral unit distilled from validated action paths and their accumulated execution experience.
Rather than planning every task entirely from primitive Actions, the agent can invoke such skills as higher-level behavioral units during future orchestration.
We represent this abstraction as
\begin{equation}
    \sigma
    =
    \mathsf{Abstract}
    \left(
        \pi,
        \mathcal{E}_{\pi}
    \right),
\end{equation}
where $\pi$ denotes a feasible action path and $\mathcal{E}_{\pi}$ denotes the experience accumulated from its concrete execution trajectories.
The resulting skill $\sigma$ preserves the reusable structure of the action path while incorporating experience about when and how it can be applied effectively.

For example, the OWM may initially support the feasible action path
\begin{equation}
    \texttt{SearchFlight}
    \rightarrow
    \texttt{SelectFlight}
    \rightarrow
    \texttt{BookFlight}.
\end{equation}
The harness may instantiate and execute this path many times under different runtime conditions.
Successful trajectories, together with their associated constraints, failures, and adaptations, can then be accumulated in memory.
Once sufficiently validated, the pattern may be encapsulated as a reusable flight-booking skill.
Future orchestration can invoke this skill directly, while the harness still grounds and adapts its internal Actions according to the current runtime state.
The skill remains grounded in the OWM, because its internal behavior must still satisfy the relevant Transitions and Constraints.

\paratitle{\bf Summary.} Finally, the complete process can therefore be summarized as
\begin{equation}
\begin{aligned}
    \underbrace{\mathsf{Feasible\ Action\ Path}}_{\mathsf{OWM}}
    &\rightarrow
    \underbrace{\mathsf{Execution\ Trajectory}}_{\mathsf{Harness\ Runtime}}
    \\
    &\rightarrow
    \underbrace{\mathsf{Experience/Memory}}_{\mathsf{Agent\ Learning}}
    \rightarrow
    \mathsf{Skill}
    \rightarrow
    \mathsf{Future\ Orchestration}.
\end{aligned}
\end{equation}
In this way, the OWM provides the structural space of valid behavior, the harness realizes this behavior in the concrete environment, and memory converts runtime trajectories into reusable experience.
Skills then compress validated experience into higher-level behavioral units, allowing the agent to progressively shift from repeatedly constructing low-level action paths toward reusing and adapting previously successful patterns.
Figure~\ref{fig:owm_memory_skill} illustrates this progression from abstract behavioral possibilities to reusable agent capabilities:
\[
\mathsf{Feasible\ Action\ Path}
\rightarrow
\mathsf{Execution\ Trajectory}
\rightarrow
\mathsf{Experience/Memory}
\rightarrow
\mathsf{Skill}
\rightarrow
\mathsf{Future\ Orchestration}.
\]

\subsection{Harness Mechanisms for World-Boundary Awareness}
\label{sec:owm_boundary}

World-boundary Blindness reflects a fundamental mismatch: the LLM reasons over an open world, while the agent must operate within a bounded one.
A central challenge is therefore to ensure that the agent does not cross this boundary during execution.
To address this issue, we introduce an OWM-constrained decision mechanism in the harness.
The key idea is to formulate agent execution as a constrained optimization problem, where the OWM defines the feasible region and the LLM searches within this region for decisions that best achieve the task goal.
The harness maintains these constraints throughout runtime.

We formulate agent execution as the following constrained optimization problem:
\begin{equation}
    \pi^{*}
    =
    \arg\max_{\pi} J(\pi; g)
    \quad
    \mathrm{s.t.}\quad
    \pi \in \mathcal{F}(\mathcal{O}, S_t),
\end{equation}
where $g$ denotes the task goal, $J(\pi;g)$ is the task objective, and $\mathcal{F}(\mathcal{O},S_t)$ denotes the feasible set defined by the OWM and the current runtime state.
The LLM searches for the best action path within this feasible set.
The feasible set $\mathcal{F}(\mathcal{O},S_t)$ is jointly determined by the runtime mechanisms of the harness.
We decompose it as
\begin{equation}
    \mathcal{F}(\mathcal{O},S_t)
    =
    \mathcal{F}_{\mathrm{ground}}
    \cap
    \mathcal{F}_{\mathrm{state}}
    \cap
    \mathcal{F}_{\mathrm{plan}}
    \cap
    \mathcal{F}_{\mathrm{exec}}.
\end{equation}
A valid action path must satisfy all of these conditions throughout execution.

\paratitle{\bf Grounding Constraints.} At the grounding layer, the harness requires every element involved in external interaction to be defined by the OWM and grounded to a currently accessible resource.
Let $\mathcal{L}_t$ denote the runtime grounding relation at time $t$, which maps an OWM element $x$ to its concrete realization in the external environment.
For every externally referenced element $x$ in $\pi$,
\begin{equation}
    \pi \in \mathcal{F}_{\mathrm{ground}}
    \quad
    \mathrm{s.t.}\quad
    x \in \mathcal{O},
    \qquad
    \mathcal{L}_t(x)\neq\varnothing.
\end{equation}
Elements that cannot be resolved through this relation are treated as outside the current agent-accessible world.

\paratitle{\bf State and Context Constraints.} State management constructs the grounded runtime state against which feasibility is evaluated.
We define
\begin{equation}
    S_t
    =
    \mathsf{Instantiate}(\mathcal{O},\mathcal{L}_t).
\end{equation}
The candidate action path must remain consistent with this runtime state:
\begin{equation}
    \pi \in \mathcal{F}_{\mathrm{state}}
    \quad
    \mathrm{s.t.}\quad
    \pi \text{ is consistent with } S_t.
\end{equation}
Context management then exposes a task-relevant view of the runtime state to the LLM:
\begin{equation}
    C_t
    =
    \mathsf{Select}(S_t,g).
\end{equation}
The LLM may reason freely over $C_t$, while information used for external execution must remain consistent with $S_t$ and the OWM.

\paratitle{\bf Planning Constraints.} At the orchestration layer, the LLM searches for an action path that best achieves the task goal within the feasible space defined by the OWM.
Given a goal $g$, it may explore a set of candidate paths,
\begin{equation}
    \Pi_g=\{\pi_1,\pi_2,\ldots,\pi_m\},
\end{equation}
and select or synthesize the path that best satisfies the task objective.
For a candidate path
\begin{equation}
    \pi=(a_1,a_2,\ldots,a_n),
\end{equation}
each Action must be defined by the OWM and satisfy the corresponding Transition and active Constraints.
Formally,
\begin{equation}
    \pi \in \mathcal{F}_{\mathrm{plan}}
    \quad
    \mathrm{s.t.}\quad
    \forall a_i\in\pi:
    \;
    a_i\in\mathcal{A},
    \;
    S_i\models\mathrm{Pre}_{a_i},
\end{equation}
with
\begin{equation}
    S_{i+1}
    =
    \mathrm{Eff}_{a_i}(S_i),
\end{equation}
while all active OWM constraints remain satisfied throughout the path.
The OWM therefore defines the feasible region of planning without prescribing a fixed workflow.
Within this region, the LLM can explore alternative action compositions and select the path that best satisfies the task objective.

\paratitle{\bf Execution Constraints.} Execution feasibility requires each selected Action to be realizable through a currently accessible runtime interface.
For every executed action $a_i$,
\begin{equation}
    \pi \in \mathcal{F}_{\mathrm{exec}}
    \quad
    \mathrm{s.t.}\quad
    \mathcal{L}_t(a_i)\neq\varnothing.
\end{equation}
The harness then instantiates the Action through its grounded resource and invokes the corresponding external interface.
This prevents the agent from using operations that are unavailable in the current accessible world.

\paratitle{\bf Monitoring and Feasibility Update.} The feasible region may change as the environment evolves during execution.
After each action, the harness observes the resulting state and updates the runtime state from $S_t$ to $S_{t+1}$.
The feasible region is then updated accordingly:
\begin{equation}
    \mathcal{F}(\mathcal{O},S_t)
    \rightarrow
    \mathcal{F}(\mathcal{O},S_{t+1}).
\end{equation}
Let $\hat{S}_{t+1}$ denote the expected state and $S_{t+1}$ the observed state.
The monitoring function
\begin{equation}
    m(\hat{S}_{t+1},S_{t+1})
    \rightarrow
    \delta_t
\end{equation}
measures the deviation between them.
If the deviation exceeds an acceptable threshold,
\begin{equation}
    \delta_t > \delta_{\max},
\end{equation}
the remaining action path is no longer assumed to be feasible.
The harness updates the runtime state and returns control to orchestration for adaptation or replanning.

The overall mechanism can therefore be summarized as
\begin{equation}
    \boxed{
    \text{LLM optimizes } J(\pi;g),
    \qquad
    \text{Harness enforces }
    \pi\in\mathcal{F}(\mathcal{O},S_t)
    }.
\end{equation}
This results in a repeated constrained-execution cycle:
\begin{equation}
\begin{aligned}
    \mathsf{Reason}
    &\rightarrow
    \mathsf{Check}
    \rightarrow
    \mathsf{Execute}
    \rightarrow
    \mathsf{Observe}
    \\
    &\rightarrow
    \mathsf{Update}
    \rightarrow
    \mathsf{Replan}.
\end{aligned}
\end{equation}
Through this cycle, the harness continuously maintains the feasibility of agent execution with respect to the OWM.
Constraint enforcement defines the feasible region within which the LLM performs reasoning and planning.
As long as the proposed behavior remains feasible, the LLM can explore alternative strategies and optimize task execution.

In this sense, World-boundary Blindness is addressed by formulating agent execution as an OWM-constrained planning problem.
The OWM defines the feasible region, the harness maintains this feasibility throughout runtime, and the LLM searches within this region for a solution that best achieves the task goal.

\section{Construction and Evolution of Ontology World Models}

\begin{figure*}[h]
    \centering
    \includegraphics[width=0.9\textwidth]
    {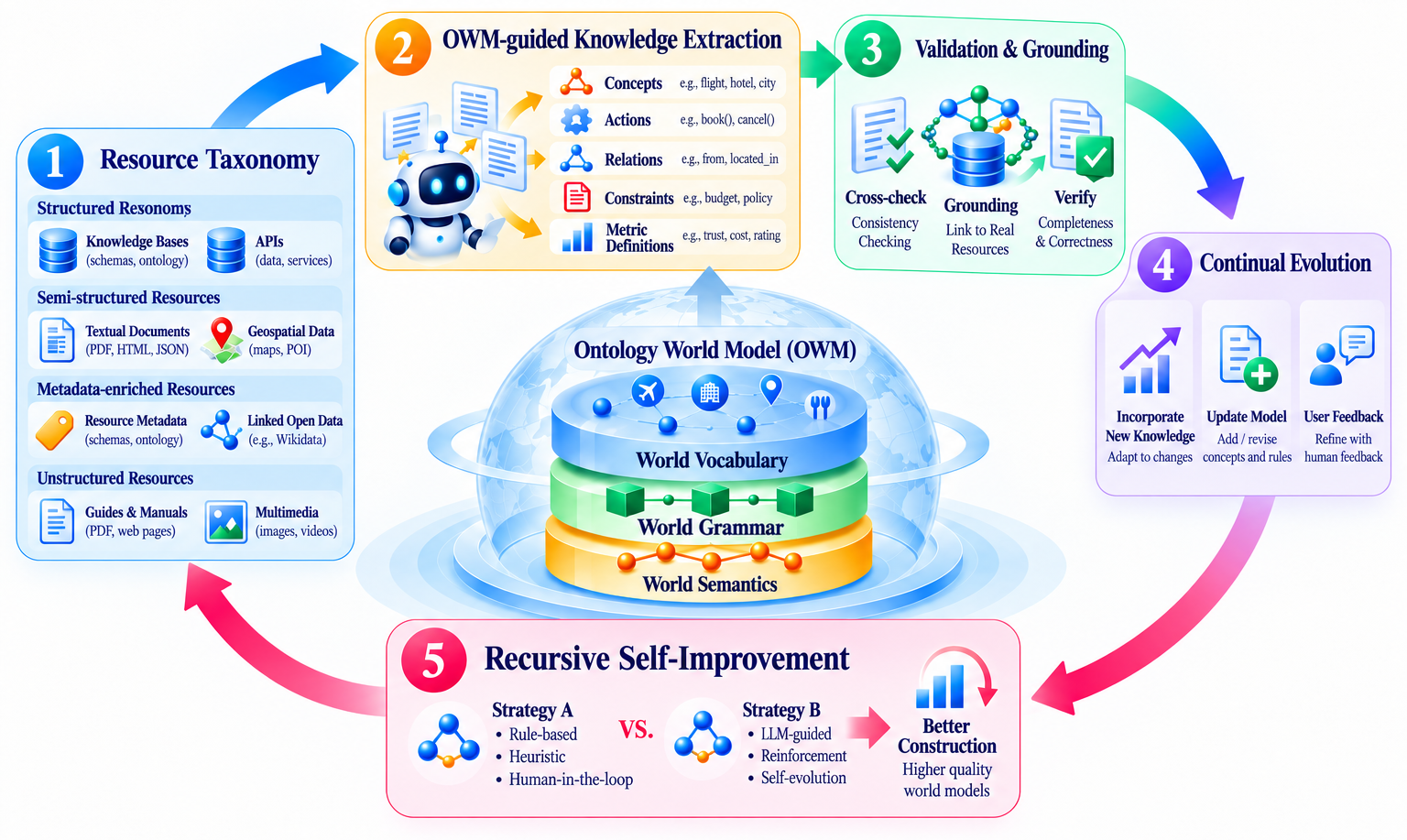}
    \caption{
        Overview of OWM Construction and Evolution.
    }
    \label{fig:owm_chapter6_overview}
\end{figure*}

The previous sections have described what an OWM is and how an OWM-native Agent operates over it.
This section addresses how an OWM can be automatically constructed and continuously maintained in dynamic agent environments, where heterogeneous resources and operational requirements evolve over time.
Figure~\ref{fig:owm_chapter6_overview} presents the overall framework, which consists of five interconnected stages.
First, we establish a taxonomy of accessible resources to characterize their different roles in OWM construction.
Second, an OWM Construction Agent progressively extracts knowledge from these resources and organizes it into the three layers of the OWM.
Third, validation and grounding ensure that the extracted knowledge is structurally consistent, supported by evidence, and linked to accessible resources where required.
Fourth, continual evolution incorporates changes in the external environment and runtime feedback to keep the OWM up to date.
Finally, Recursive Self-Improvement (RSI) enables the agent to evaluate alternative construction strategies and refine the procedures used to construct and maintain the OWM.
Together, these stages establish a unified framework for automated OWM construction, validation, and evolution, with RSI providing a mechanism for progressively improving the construction process itself.

\subsection{Resource Taxonomy for OWM Construction}

The resources accessible to an agent differ not only in their structural richness, but also in how they should be incorporated into an OWM.
Some resources can be directly mapped into ontology elements, while others mainly serve as external resources that should be linked rather than fully represented.
We therefore distinguish four categories of resources according to their structure and the corresponding OWM construction strategy:
\begin{itemize}
    \item \textbf{Structured Resources.} Structured resources expose explicit machine-readable organization and can therefore provide relatively direct evidence for OWM construction.
    Typical examples include database schemas, knowledge graphs, API specifications, tool schemas, and formally defined interfaces.
    Different structured resources contribute different types of information.
    A database schema mainly describes structural types, including tables, attributes, keys, and relationships, while concrete records remain outside the schema itself.
    A knowledge graph may additionally contain instance-level entities and factual relations, which can support both ontology induction and runtime grounding.
    API and tool specifications describe executable capabilities through their input and output signatures and can therefore provide evidence for Actions and their associated operational structures.
    Structured resources thus provide the most reliable starting point for constructing the Vocabulary and Grammar of an OWM.

    \item \textbf{Semi-structured Resources.} Semi-structured resources contain explicit fields, tags, or hierarchical organization, but their semantics are only partially specified.
    Examples include JSON, XML, YAML, HTML pages, configuration files, logs, and partially structured documents.
    Their visible structure can usually be parsed directly, while its mapping to OWM elements still requires interpretation.
    For example, a JSON object containing the fields \texttt{flight\_no}, \texttt{from}, and \texttt{to} provides an explicit structural pattern.
    However, the construction agent still needs to infer that the object represents a \texttt{Flight}, that \texttt{flight\_no} is a Property of \texttt{Flight}, and that \texttt{from} and \texttt{to} correspond to relations such as \texttt{departsFrom} and \texttt{arrivesAt}.
    Semi-structured resources therefore require both structural parsing and semantic mapping to the Vocabulary, Grammar, and Semantics of the OWM.

    \item \textbf{Metadata-enriched Unstructured Resources.} Some resources contain unstructured primary content but are accompanied by structured metadata.
    Typical examples include documents, images, audio, and videos with metadata such as title, author, source, time, category, location, or file hierarchy.
    From a data perspective, such resources can be viewed as a special form of semi-structured data, but they play a distinct role in OWM construction.
    The metadata provides a structured description of the resource itself and can therefore be incorporated into the OWM.
    The underlying unstructured content does not need to be fully represented in the ontology.
    Instead, it can remain an external resource linked to the corresponding OWM element through grounding.
    For example, a policy document may be represented through its type, title, issuing department, date, and category, while the full PDF remains externally accessible through a resource link.

    \item \textbf{Unstructured Resources.} Unstructured resources provide little or no explicit machine-readable organization.
    They include free-form text, images, audio, and video without sufficiently informative metadata.
    In these cases, the construction agent must extract world knowledge primarily from the content itself.
    Language and vision-language models can be used to identify candidate Concepts, Relations, Actions, Constraints, and Semantic Definitions from such resources.
    For example, a business document may describe a decision rule or metric definition only in natural language, while an image or video may reveal objects, spatial relations, states, or possible interactions.
    Compared with the other resource types, knowledge extracted from unstructured content generally requires stronger semantic inference and therefore benefits more from cross-source validation.~\footnote{It is worth noting that an unstructured resource may play two different roles in OWM construction. In some cases, its content serves as a source of information from which OWM elements are extracted. In other cases, the resource itself is retained as an external resource and linked to the corresponding OWM element through grounding. These two roles are not mutually exclusive and should be determined according to the modeling objective and the expected use of the resource.}
\end{itemize}

Different OWM construction strategies correspond to the four categories as:
\begin{equation}
\begin{aligned}
    \mathsf{Structured}
    &\rightarrow
    \mathsf{Direct\ Structural\ Extraction},\\
    \mathsf{Semi\text{-}structured}
    &\rightarrow
    \mathsf{Structural\ Parsing + Semantic\ Mapping},\\
    \mathsf{Metadata\text{-}enriched\ Unstructured}
    &\rightarrow
    \mathsf{Metadata\ Modeling + Resource\ Linking},\\
    \mathsf{Unstructured}
    &\rightarrow
    \mathsf{Content\text{-}level\ Knowledge\ Extraction}.
\end{aligned}
\end{equation}
This taxonomy provides an operational basis for automated OWM construction.
Structured resources can first establish a reliable skeleton of the modeled world.
Semi-structured resources can then extend this structure through semantic interpretation.
Metadata-enriched resources allow external content to be positioned and linked without being fully incorporated into the ontology, while unstructured resources provide additional knowledge that cannot be recovered from explicit schemas alone.

\subsection{OWM-guided Knowledge Extraction}

We introduce a dedicated OWM Construction Agent to automatically construct an OWM from heterogeneous accessible resources.
The agent progressively extracts knowledge from these resources and organizes it according to the three-layer structure of the OWM: World Vocabulary, World Grammar, and World Semantics.
The construction process follows the resource taxonomy introduced above, starting with resources that expose explicit structure and gradually incorporating information that requires more extensive semantic interpretation.

The construction process is iterative.
Specifically, let $\mathcal{R}^{(k)}$ denote the resources processed in round $k$, and let
\begin{equation}
    \mathcal{O}^{(k)}
    =
    \left(
        \mathcal{V}^{(k)},
        \mathcal{G}^{(k)},
        \mathcal{M}^{(k)}
    \right)
\end{equation}
denote the OWM constructed after round $k$.
Starting from an initial model $\mathcal{O}^{(0)}$, the construction agent extracts candidate knowledge from each resource category using the current OWM as a reference, and integrates the resulting information to obtain the next model:
\begin{equation}
    \mathcal{O}^{(k+1)}
    =
    \mathsf{Integrate}
    \left(
        \mathcal{O}^{(k)},
        \mathsf{Extract}
        \left(
            \mathcal{R}^{(k+1)},
            \mathcal{O}^{(k)}
        \right)
    \right).
\end{equation}
Here, $\mathsf{Extract}$ identifies candidate elements and relationships from the current resources, while $\mathsf{Integrate}$ aligns the extracted knowledge with the existing OWM and incorporates the resulting additions or revisions.

The resource categories are processed in the following order:
\begin{equation}
\begin{aligned}
    \mathcal{R}^{(1)}
    &: \text{Structured Resources},\\
    \mathcal{R}^{(2)}
    &: \text{Semi-structured Resources},\\
    \mathcal{R}^{(3)}
    &: \text{Metadata-enriched Unstructured Resources},\\
    \mathcal{R}^{(4)}
    &: \text{Unstructured Resources}.
\end{aligned}
\end{equation}
For each resource category, the construction agent performs the following steps to extract and integrate knowledge into the three layers of the OWM:
\begin{itemize}
    \item \textbf{Resource Parsing.} The agent selects a parsing strategy according to the resource type.
    For structured resources, it retrieves database schemas, knowledge-graph structures, and interface specifications through available parsers or APIs.
    For semi-structured resources, it parses fields, tags, and hierarchical organization before interpreting their meanings.
    For metadata-enriched unstructured resources, it extracts metadata and resolves the location of the underlying content.
    For unstructured resources, it uses language or vision-language models to identify relevant content and candidate world elements.
    The output of this step is a normalized representation of the resource, including its extracted content, structural information, source identifier, and provenance.
    This representation provides a common basis for subsequent knowledge extraction.

    \item \textbf{Vocabulary Extraction.} The agent identifies candidate Concepts, Properties, and Actions from the parsed resources.
    Database tables and fields may suggest Concepts and Properties, knowledge graphs may provide entity types and relationships that help identify Concepts, and API operations may reveal available Actions.
    For unstructured documents, language models can identify domain entities and their attributes from textual descriptions.
    The agent compares each candidate with the existing Vocabulary using names, descriptions, types, and contextual evidence.
    Candidates that correspond to existing elements are aligned with them, while genuinely new elements are proposed for addition.
    This process reduces duplication and promotes consistent terminology across heterogeneous sources.

    \item \textbf{Grammar Extraction.} The agent extracts the structural and behavioral rules governing the identified world elements.
    Schema relationships and knowledge-graph edges provide evidence for Relations, while recurring structural patterns may suggest Schemas.
    API specifications, operational procedures, and execution descriptions can provide evidence for Transitions and Constraints.
    Extracted rules are linked to the corresponding Vocabulary elements.
    For example, a foreign-key relationship may suggest a Relation, while an API operation with documented preconditions and effects may provide evidence for a Transition.
    When the available evidence is insufficient to establish a rule, the agent retains it as a candidate for subsequent validation.

    \item \textbf{Semantic Extraction.} The agent identifies the meanings and interpretations associated with the extracted Vocabulary and Grammar.
    It uses field descriptions, API documentation, domain documents, and multimodal evidence to infer the intended meanings of Concepts, Relations, Actions, and Constraints.
    When sources specify how quantities are calculated, aggregated, or interpreted, the agent extracts the corresponding Metric Definitions.
    The resulting definitions are associated with the relevant OWM elements.
    If different sources provide conflicting interpretations, the agent preserves their provenance and records the conflict for subsequent validation rather than arbitrarily selecting one interpretation.

    \item \textbf{Element Alignment and Incremental Integration.} After extracting knowledge from the current resource category, the agent aligns the candidate elements across the three OWM layers.
    It determines whether each candidate should be mapped to an existing element, added as a new element, or used to revise an existing definition.
    The resulting changes are represented as
        \begin{equation}
        \begin{aligned}
            \Delta\mathcal{O}^{(k+1)}
            =
            \big(
                \Delta\mathcal{V}^{(k+1)},
                \Delta\mathcal{G}^{(k+1)},
                \Delta\mathcal{M}^{(k+1)}
            \big).
        \end{aligned}
        \end{equation}
        The agent then integrates these changes into the current OWM.
        This step includes merging equivalent elements, adding newly identified definitions and rules, and recording unresolved conflicts.
        The resulting candidate model is passed to the validation and grounding procedures described in the following subsection.
\end{itemize}
The three extraction processes are interdependent.
A newly identified Concept may require additional Relations and semantic definitions, while a newly discovered Action may reveal previously unspecified Transitions or Constraints.
The construction agent therefore jointly organizes the extracted knowledge across Vocabulary, Grammar, and Semantics, revisiting earlier elements when new evidence warrants a revision.

Overall, OWM construction is a progressive knowledge-extraction process in which the construction agent transforms heterogeneous resources into a unified world model.
Early rounds establish its structural foundation, while later rounds enrich and refine its relations, constraints, and semantics.
The evolving OWM, in turn, guides the interpretation of subsequent resources, enabling the construction process to build upon and revise its accumulated knowledge.

\subsection{Validation and Grounding}
\label{sec:owm_validation}

Knowledge extracted from heterogeneous resources may contain structural errors, conflicting descriptions, or unsupported interpretations.
The OWM Construction Agent therefore validates candidate elements before incorporating them into the operational model.
This process combines structural validation, evidence-based verification, and resource-level grounding.
The validation results determine which elements can be accepted, which require revision, and which must remain unresolved.
\begin{itemize}
    \item \textbf{Structural Validation.} The construction agent translates the structural requirements of the OWM into machine-checkable conditions.
    For example, domain and range specifications are used to verify Relations, input and output types are checked against the corresponding Vocabulary, and action preconditions and effects are checked against the defined Transitions and Constraints.
    These checks can be implemented using schema validators, type checking, and constraint solvers.
    Let $x$ be a candidate OWM element and let $\Phi_{\mathcal{O}}(x)$ denote the structural conditions imposed by the current OWM.
    The element passes structural validation if
        \begin{equation}
            \mathsf{Valid}_{\mathrm{struct}}(x)
            =
            \mathbb{I}\big[\Phi_{\mathcal{O}}(x)\big]
            =1,
        \end{equation}
        where $\mathbb{I}[\cdot]$ is an indicator function.
        Elements that violate these conditions are rejected or revised before integration.

    \item \textbf{Evidence-based Validation.} The construction agent maintains provenance links between candidate elements and their source evidence.
    When multiple resources describe the same element, it compares their extracted definitions and checks whether they are mutually consistent.
    This can be implemented by matching candidate elements across sources, normalizing their representations, and applying rule-based comparisons or LLM-assisted semantic verification.
    For example, an API specification may mark a parameter as required while a business document describes it as optional.
    The agent identifies the discrepancy and examines the source definitions and their contexts before resolving it.
    Let $\mathcal{E}(x)$ denote the evidence collected for a candidate element $x$.
    Its evidential validity is assessed by
        \begin{equation}
            \mathsf{Valid}_{\mathrm{evidence}}(x)
            =
            \mathsf{Verify}\big(x,\mathcal{E}(x)\big).
        \end{equation}
        When the evidence is insufficient or contradictory, the element is retained as unresolved rather than being treated as an established fact.

    \item \textbf{Resource Grounding.} The construction agent resolves OWM elements to concrete resources using identifiers, URIs, API endpoints, registry entries, or other resource locators extracted from the source materials.
    Let $\mathcal{L}_t$ denote the grounding relation at runtime $t$:
        \begin{equation}
            \mathcal{L}_t:x\mapsto r_x,
        \end{equation}
        where $r_x$ is the external resource associated with an OWM element $x$.
        The agent checks whether the resource can be resolved and accessed.
        For executable Actions, it additionally verifies the interface specification and, where safe, performs a non-destructive test to check whether the interface behaves as expected.
        Grounding is operationally valid when the resource is successfully resolved and the required access conditions are satisfied:
        \begin{equation}
            \mathsf{Valid}_{\mathrm{ground}}(x,t)
            =
            \mathbb{I}\big[
            \mathsf{Resolve}_t(x)=r_x
            \land
            \mathsf{Accessible}_t(r_x)
            \big].
        \end{equation}
        Resource availability and permissions may change over time, so grounding results must be revalidated when the environment or interface changes.
\end{itemize}

The construction agent uses these validation results to determine the status of each candidate element.
Structurally inconsistent elements are rejected or revised, while elements with insufficient or conflicting evidence remain pending.
Elements that require external interaction must also satisfy the relevant grounding conditions before being exposed as executable capabilities.
Abstract elements that do not require direct resource access may remain valid without an individual grounding link.

\subsection{Continual Evolution of OWM}
\label{sec:owm_evolution}

An OWM must evolve as the environment it describes changes.
User interactions may clarify previously ambiguous concepts, metric definitions, and business rules.
External resources may introduce new entities, interfaces, or constraints, while agent execution may reveal discrepancies between the modeled world and actual environmental behavior.
These changes require a mechanism that continuously connects agent execution with OWM maintenance.
We therefore introduce a feedback-driven evolution mechanism in which the agent interacts with the external environment, observes the resulting changes, and updates the OWM based on validated evidence.
The evolution mechanism consists of three interconnected steps:
\begin{itemize}
    \item \textbf{Feedback Collection and Deviation Detection.} During execution, the agent receives feedback from the external environment, including observed state changes, execution results, interface responses, and user clarifications.
    The system compares these observations with the expectations encoded in the current OWM to identify potential discrepancies.
    Let $\mathcal{O}_t$ denote the current OWM, $\mathcal{E}_t$ the external environment, and $\mathcal{H}_t$ the accumulated interaction and execution history.
    The candidate changes are identified by
    \begin{equation}
        \Delta\mathcal{O}_t
        =
        \mathsf{Discover}
        \left(
            \mathcal{O}_t,
            \mathcal{E}_t,
            \mathcal{H}_t
        \right).
    \end{equation}
    The discovered changes may indicate missing elements, outdated definitions, incorrect transitions, or constraints that were not previously captured.
    The system must distinguish changes in the current world state from changes in the world model itself.
    For example, a flight changing from available to booked requires a runtime state update, whereas a change in the booking interface or its preconditions may require revising the corresponding Action or Transition in the OWM.

    \item \textbf{Feedback-driven OWM Update.} The system analyzes the identified discrepancies and proposes corresponding model revisions.
    Depending on the evidence, these revisions may introduce new Vocabulary elements, modify Grammar components such as Relations, Transitions, and Constraints, or refine Semantics, including Metric Definitions and business rules.
    Before integration, candidate revisions undergo structural validation, evidence verification, and grounding checks.
    Unresolved or unsupported changes are retained as pending candidates rather than incorporated directly into the operational OWM.
    The update process is expressed as
    \begin{equation}
        \mathcal{O}_{t+1}
        =
        \mathsf{Update}
        \left(
            \mathcal{O}_t,
            \Delta\mathcal{O}_t
        \right),
    \end{equation}
    where $\mathsf{Update}$ incorporates only revisions that satisfy the relevant validation requirements.
    This mechanism allows the OWM to remain synchronized with changes in the accessible world while preserving the distinction between observed facts, inferred knowledge, and unverified hypotheses.

    \item \textbf{Iterative Evaluation and Improvement.} The updated OWM is used to guide subsequent planning and execution.
    The system evaluates whether the revisions improve the consistency between the modeled world and observed behavior, and whether they help the agent complete tasks more reliably.
    If discrepancies persist, the resulting execution experience provides new evidence for further revision.
    If an update introduces errors or degrades performance, the system may revise or revert the corresponding changes.
    This creates a continuous feedback loop:
    \begin{equation}
        \boxed{
        \begin{aligned}
        \text{Execute}
        \rightarrow \text{Observe}
        \rightarrow \text{Evaluate}
        \rightarrow \text{Update OWM}
        \rightarrow \text{Execute Again}.
        \end{aligned}
        }
    \end{equation}
    Through repeated iterations, the agent can progressively improve the OWM and use the refined model to support subsequent decisions.

\end{itemize}

This feedback-driven mechanism establishes a continuous connection between the external environment, agent execution, and world-model maintenance.
OWM evolution is therefore not limited to initial knowledge extraction or occasional manual updates.
It becomes an ongoing process in which environmental changes and execution experience provide evidence for model revision, while the revised OWM guides future behavior.
This mechanism also provides a foundation for Recursive Self-Improvement (RSI), where the process extends beyond maintaining an accurate world model to systematically evaluating and improving the agent's own capabilities.

\subsection{Recursive Self-Improvement for OWM Construction}
\label{sec:owm_rsi}

Constructing an OWM involves multiple interdependent decisions, including resource selection, knowledge extraction, element alignment, and validation.
Different construction strategies may produce OWMs with different levels of completeness, accuracy, and grounding quality, even when applied to the same scenario.
Moreover, a strategy that works well for one scenario may be ineffective for another because their resources, domain requirements, and structural complexity differ.
These variations motivate a mechanism that can learn how to construct an OWM, rather than relying on a fixed construction procedure.

We introduce Recursive Self-Improvement (RSI) to automate both the construction of OWMs and the refinement of the strategies used to construct them.
The central idea is to treat OWM construction as an iterative optimization process.
The construction agent explores alternative strategies, evaluates the resulting OWMs, and uses the evaluation feedback to improve subsequent construction decisions.
This process operates at three interconnected levels:

\begin{itemize}

    \item \textbf{Construction Strategy Optimization.} Given a target scenario, the agent explores alternative construction strategies, including resource exploration order, knowledge extraction methods, and validation procedures.
    Let $s$ denote the target scenario and $\Theta_s$ the set of candidate construction strategies available for that scenario.
    Each strategy $\theta\in\Theta_s$ specifies a configuration of the construction process, including how resources are selected, how knowledge is extracted, and how the resulting elements are aligned and validated.
    The objective is to identify a strategy that produces a high-quality OWM under the available resource and computational constraints:
    \begin{equation}
        \theta_s^*
        =
        \arg\max_{\theta\in\Theta_s}
        J_{\mathrm{build}}
        \left(
            \mathsf{Construct}(s,\theta)
        \right),
    \end{equation}
    where $\mathsf{Construct}(s,\theta)$ denotes the OWM produced by applying strategy $\theta$ to scenario $s$, and $J_{\mathrm{build}}$ evaluates its construction quality.
    The evaluation may consider structural consistency, knowledge coverage, semantic accuracy, grounding validity, and construction cost.
    By comparing the outcomes of different strategies, the agent can learn which construction procedures are more effective for the target scenario.
    The optimization seeks an effective strategy within the available search space and budget, rather than assuming that a globally optimal strategy can always be found.

    \item \textbf{OWM Refinement.} Strategy optimization determines how the OWM should be constructed, while model refinement improves the resulting OWM itself.
    Based on evaluation results, the agent identifies missing concepts, incomplete relations, incorrect transitions, unsupported constraints, and ambiguous semantic definitions.
    It then revisits relevant resources, extracts additional evidence, and proposes targeted revisions to the current model.
    Let $\mathcal{O}^{(k)}$ denote the OWM at iteration $k$.
    The model is updated according to
    \begin{equation}
        \mathcal{O}^{(k+1)}
        =
        \mathsf{Update}
        \left(
            \mathcal{O}^{(k)},
            \Delta\mathcal{O}^{(k)}
        \right),
    \end{equation}
    where $\Delta\mathcal{O}^{(k)}$ denotes the candidate revisions identified during iteration $k$.
    The revisions may extend or correct the Vocabulary, Grammar, or Semantics.
    They are incorporated only after satisfying the relevant validation and grounding requirements.
    In this way, evaluation feedback guides the agent toward specific deficiencies instead of triggering indiscriminate reconstruction.

    \item \textbf{Construction Process Improvement.} The agent also learns from the outcomes of previous construction attempts.
    For example, repeated extraction failures may indicate that a resource requires a different parser or a different extraction strategy.
    Persistent conflicts may motivate additional cross-source verification, while grounding failures may indicate that resource discovery or interface resolution needs to be revised.
    The agent uses such evidence to adjust its construction procedures and generate improved candidate strategies for subsequent iterations.
    Denoting the strategy used at iteration $k$ by $\theta^{(k)}$, this process can be expressed as
    \begin{equation}
        \theta^{(k+1)}
        =
        \mathsf{ImproveStrategy}
        \left(
            \theta^{(k)},
            \mathcal{E}^{(k)}
        \right),
    \end{equation}
    where $\mathcal{E}^{(k)}$ summarizes the evaluation results and construction experience accumulated during iteration $k$.
    The revised strategy guides subsequent resource exploration, knowledge extraction, and validation.

\end{itemize}

These three levels form a recursive optimization loop.
The construction strategy determines how an OWM is produced; evaluation reveals deficiencies in the resulting model and construction process; and the identified deficiencies guide both model revision and strategy improvement.
The overall process can be summarized as
\begin{equation}
\begin{aligned}
    &\text{Strategy Selection}
    \rightarrow \text{OWM Construction}\\
    &\rightarrow \text{Evaluation}
    \rightarrow \text{Model and Strategy Refinement}\\
    &\rightarrow \text{Subsequent Construction}.
\end{aligned}
\end{equation}

The loop continues until the OWM satisfies the required quality criteria, the available construction budget is exhausted, or further iterations no longer yield sufficient improvement.
Candidate revisions and strategies are evaluated before acceptance, allowing the system to reject ineffective changes or revert to a previous version when necessary.

Through this mechanism, RSI extends OWM construction from a predefined extraction pipeline to an adaptive process that learns from its own construction outcomes.
It enables the construction agent to improve both the OWM and the procedures used to build and maintain it.
The resulting framework provides a principled basis for scenario-specific construction strategy learning and continual OWM improvement, while preserving validation and grounding as requirements for operational use.

\section{OWM-based Predictive World Model}
\label{sec:predictive_owm}

The OWM provides an explicit description of the agent-accessible world, while its Harness maintains the feasibility of execution.
An agent may have several feasible plans for completing the same task.
Choosing among them requires estimating what will happen after each action and how the resulting states will affect task completion, cost, and risk.
Predicting these consequences before execution helps the agent compare candidate plans and select a suitable solution.

In this section, we extend OWM with a predictive world model.
This predictive capability provides two important benefits:
\begin{itemize}
    \item First, the agent can predict the consequences of candidate actions before execution, taking into account possible environmental changes and other economic agents' responses.
    This helps it avoid likely failures and reduce unnecessary trial-and-error.
    \item Second, the agent can compare feasible plans according to their predicted outcomes, costs, and risks.
    These predictions support the Solver's selection and can also be presented to the user to support decision making.
\end{itemize}
This predictive model is learned over the states, actions, and transitions defined by the OWM, and we refer to it as an \emph{OWM-based Predictive World Model}.
We instantiate this predictive capability in economic environments using an Economic World Model (EWM)~\cite{cong2025ewmddge,han2026economic}.

\subsection{Overall Architecture: OWM, Predictive Model, and Solver}

This section describes how the OWM-based Predictive World Model interacts with the OWM and the OWM-native Harness.
From a decision-making perspective, AI agents completing a user task can be viewed as an optimization problem.
Given the current state $S_t$ and a user goal $g$, the OWM defines a {\em Feasible Solution Space} $\mathcal F(\mathcal O,S_t)$, while the agent, through the orchestration and control mechanisms of the Harness, acts as a {\em Solver} that searches this space for a feasible or high-quality solution:
\begin{equation}\label{eq:obj_2}
\pi^*
=
\arg\max_{\pi \in \mathcal F(\mathcal O,S_t)}
J(\pi;g),
\end{equation}
where $\pi$ denotes a candidate plan, $\mathcal F(\mathcal O,S_t)$ is the feasible solution space defined by the OWM under the current runtime state $S_t$, and $g$ denotes the goal specified by the user task.
The objective function $J(\pi;g)$ measures how well the plan satisfies this goal.
A candidate plan can be an action path or a policy that selects the next action from the current runtime state.
The Harness checks each selected action against the OWM constraints and updates the feasible space after observing the result, as described in Section~\ref{sec:owm_boundary}.

Searching for a good solution in Eq.~\eqref{eq:obj_2} can be expensive.
The solver may need to explore many candidate actions and action paths, and evaluating them through actual interaction with the environment can consume substantial time, computation, and execution cost.
The OWM-based Predictive World Model is introduced to improve this search process.
By estimating the possible outcomes, values, and costs of candidate solutions before execution, the predictive model helps the solver reduce unnecessary search.
It can deprioritize unpromising alternatives or compare candidate plans without executing each of them in the real environment.
The predictive model provides forward information that makes the optimization process more efficient and helps the solver identify higher-quality solutions with less search and execution cost.
As summarized in Table~\ref{tab:owm_predictive_solver}, the OWM defines the feasible space, the predictive world model provides forward evaluation, and the solver searches for a suitable solution within this space.

\begin{table}[t]
\centering
\caption{Roles of OWM, the predictive world model, and the solver in agent decision making.}
\label{tab:owm_predictive_solver}
\begin{tabular}{lll}
\toprule
\textbf{Component} & \textbf{Function in Optimization} & \textbf{Core Question} \\
\midrule
OWM
& Defines the feasible solution space
& Where can I act? \\

Predictive World Model
& Forward evaluation of candidate solutions
& What may happen? \\

Solver
& Searches and selects solution
& What should I do? \\
\bottomrule
\end{tabular}
\end{table}

\begin{figure*}[t]
\centering
\includegraphics[width=0.9\textwidth]
{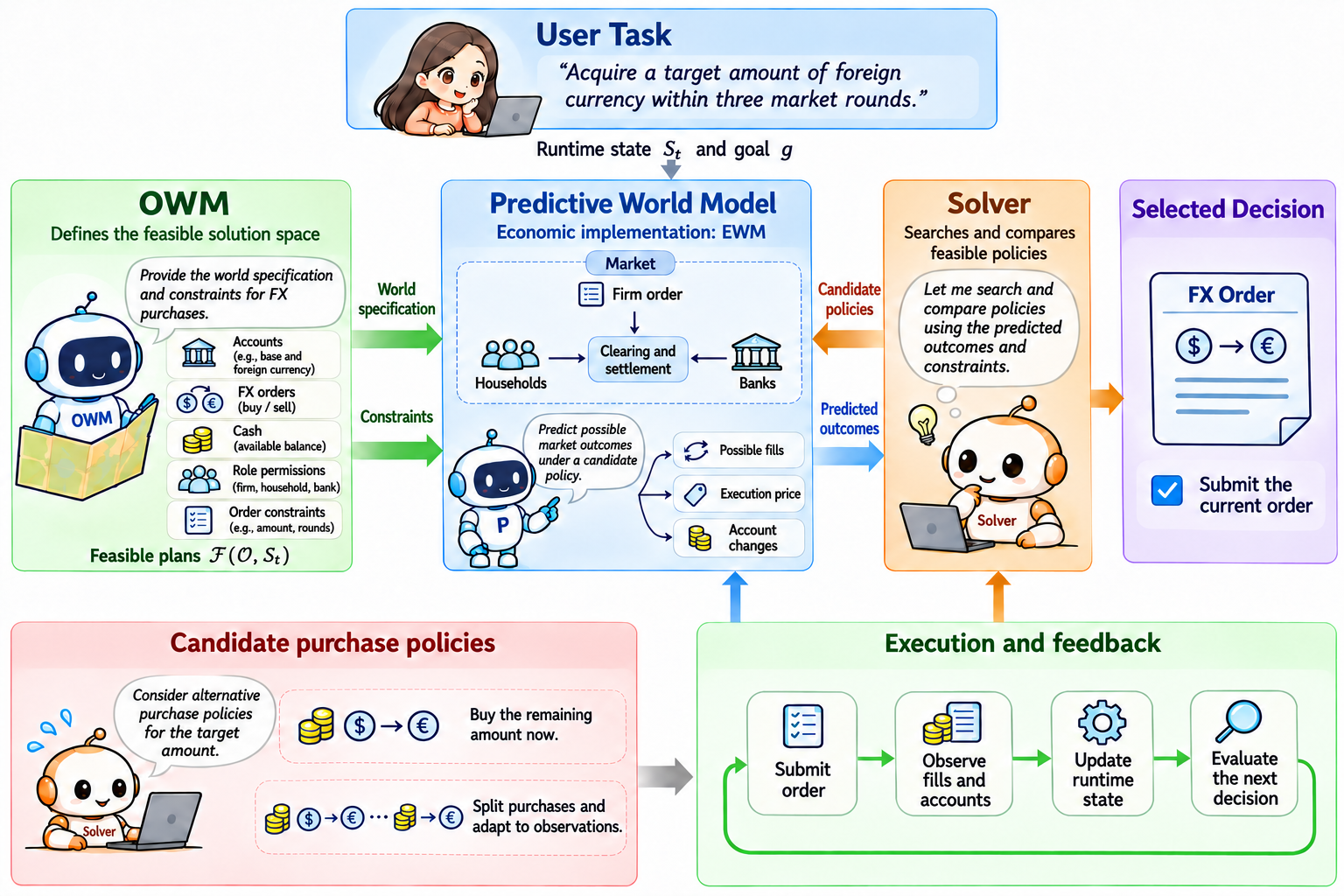}
\caption{
OWM-based predictive decision making in a foreign exchange purchase task.
The OWM defines the feasible solution space, the predictive world model evaluates candidate plans before execution through EWM counterfactual rollouts, and the solver uses these predictions to guide search and selection.
The Harness executes the current order and returns observations for the predictive model and Solver to evaluate the next decision.
This reduces unnecessary real-world interaction and lowers search and execution costs.
}
\label{fig:owm_predictive_solver}
\end{figure*}

The Solver in the optimization problem defined in Eq.~\eqref{eq:obj_2} is responsible for planning, search, and solution selection.
The solver itself is algorithm-agnostic, accommodating approaches such as AlphaPortfolio's deep reinforcement learning for portfolio choice~\cite{cong2021alphaportfolio} and AlphaManager's robust policy search with a learned corporate environment~\cite{campello2025alphamanager}.
Depending on the task and the structure of the solution space, it may be implemented using heuristic search, Monte Carlo Tree Search, model-based reinforcement learning, model predictive control, or LLM-guided planning:
\begin{equation}
\mathsf{Solver}
\in
\{
\text{Heuristic Search},
\text{MCTS},
\text{Model-based RL},
\text{MPC},
\text{LLM-guided Planning},
\ldots
\}.
\end{equation}
Regardless of the specific solver, the predictive world model can provide useful forward information during optimization.
In heuristic search or MCTS, it can predict the outcomes of candidate branches and help prune or prioritize the search tree.
In model-based reinforcement learning, it serves as a learned environment model for simulating future transitions and evaluating policies.
In model predictive control, it predicts future system states under candidate action sequences and supports receding-horizon optimization.
In LLM-guided planning, it can pre-evaluate candidate plans and re-rank them according to their predicted outcomes, costs, and risks.
Thus, the predictive world model provides a common forward-evaluation mechanism that can support different optimization paradigms without being tied to a specific solver.
The relationship among the OWM, predictive world model, and solver is illustrated in Figure~\ref{fig:owm_predictive_solver}.

Section~\ref{sec:predictive_modes} uses a firm's foreign exchange purchase to illustrate how an EWM couples next-action prediction and next-state prediction through counterfactual rollouts to help the Solver compare feasible plans.

\subsection{Three Operating Modes of the Predictive World Model}
\label{sec:predictive_modes}

The OWM-based Predictive World Model supports three operating modes: \emph{Outcome Prediction}, \emph{Impact Prediction}, and \emph{Trajectory Simulation and Evaluation}.
Consider a firm (the focal agent) that aims to buy a given amount of foreign currency within three market rounds.
Following the \texttt{FXMarket-v0} setting~\cite{han2026economic}, the market includes heterogeneous economic agents---households and banks---whose orders affect the firm's execution price and filled quantity through endogenous aggregation and market clearing.
The firm's Solver compares buying the remaining amount now with splitting purchases across rounds and adjusting later orders to observed fills and market information.
Table~\ref{tab:fx_owm_ewm} summarizes how the OWM specification instantiates this \texttt{FXMarket-v0} EWM, and the three modes use the resulting counterfactual rollouts to evaluate the current order, its effects on the remaining task, and the complete purchase policy.

\begin{table*}[t]
\centering
\caption{Instantiating the \texttt{FXMarket-v0} Economic World Model from an OWM specification.}
\label{tab:fx_owm_ewm}
\begin{tabular}{p{3.2cm} p{5.4cm} p{5.4cm}}
\toprule
\textbf{OWM Layer / Component} & \textbf{Specification in \texttt{FXMarket-v0}} & \textbf{Role in the EWM Implementation} \\
\midrule
 World Vocabulary
& Economic agent roles (firm, household, bank), accounts, cash balance, FX inventory, remaining requirement, and orders.
& Defines the state schema and action spaces for heterogeneous economic agents. \\
\addlinespace
 World Grammar
& Public and private information channels, role permissions, budget/inventory/exposure constraints, and batch-clearing rules.
& Governs agent observations, order validation (\texttt{reject\_and\_log}), and endogenous market clearing (\texttt{batch\_clearing}). \\
\addlinespace
 World Semantics
& Exchange-rate direction, currency units, purchase cost, and remaining-requirement metrics.
& Standardizes state interpretation, execution records, and trajectory evaluation ($h_\phi$). \\
\addlinespace
 Harness \& Alignment
& Runtime grounding, monitoring against observed fills, and execution logging.
& Connects counterfactual rollouts to real order execution, co-evolution, and real-world alignment. \\
\bottomrule
\end{tabular}
\end{table*}

\paragraph{Outcome Prediction.}
The first mode predicts how the world state may change after a candidate action is executed.
Given the current state $S_t$ and an action $a_t$, the model predicts
\begin{equation}
\hat S_{t+1}\sim f_\theta(\cdot\mid S_t,a_t).
\end{equation}
Here, $f_\theta$ represents the distribution of the next runtime state.
For the firm, this means predicting the filled quantity, execution price, account changes, and public market information resulting from a proposed order.
To predict these outcomes, the EWM couples agent-level next-action prediction with economy-level next-state prediction through the endogenous aggregation and market-clearing rules specified by the OWM (Table~\ref{tab:fx_owm_ewm}).
Using the three-layer OWM specification from Section~\ref{sec:owm}, the EWM configures the heterogeneous economic agents, their public and private information channels, their feasible action spaces and constraints, and the market-clearing mechanism.

A prediction query begins with the firm's runtime state $S_t^{\mathrm{firm}}$, which corresponds to $S_t$ in Section~\ref{sec:owm_boundary}.
It contains the firm's private account information, public market observations, relevant history, and remaining task requirements.
The Harness obtains this state through its accessible resources and selects the task-relevant context $C_t$ for the LLM.
To simulate how other economic agents respond, the EWM initializes a complete economic state
\begin{equation}
W_t=\bigl(x_t,\{z_t^i\}_i,\{b_t^i\}_i,\Gamma_t\bigr),
\end{equation}
where $x_t$ is the aggregate economic state (including public market variables), $z_t^i$ is economic agent $i$'s private state, $b_t^i$ is its belief state, and $\Gamma_t$ specifies the institutional environment~\cite{han2026economic}.
Each economic agent receives its observation $S_t^i$ through its public and private information channels.

The EWM constructs initial worlds whose firm-visible information matches $S_t^{\mathrm{firm}}$ and whose state satisfies the applicable constraints.
Historical log statistics, estimates from calibrated decision rules, and evidence-supported scenarios provide the initial values for other economic agents' private states and belief states.
The evidence can support several compatible worlds, which are carried through the counterfactual rollout as alternative scenarios.

Within each world, the firm generates its order from the candidate policy $\pi$, while households and banks follow their economic decision rules.
Their information channels, action spaces, and constraints are configured from the same $\mathcal O$.
Economic agents update their belief states from their observations and history before choosing orders.
Writing the other economic agents' decision rules for next-action prediction as $\mu_\eta^i$, where $\eta$ collects the learnable decision-rule and environment parameters, the joint orders are
\begin{equation}
\begin{aligned}
a_t^{\mathrm{firm}}&=\pi(S_t^{\mathrm{firm}}),\\
a_t^i&\sim\mu_\eta^i(\cdot\mid S_t^i),\quad i\ne\mathrm{firm},\\
A_t&=(a_t^{\mathrm{firm}},A_t^{-\mathrm{firm}}).
\end{aligned}
\end{equation}
All economic agents generate the current batch's orders from their own pre-submission observations.

The shared runtime validates these orders against the World Grammar and records rejected orders under the EWM \texttt{reject\_and\_log} policy.
Accepting a \texttt{buy\_fx} order records the order and reserves any required funds.
At the round boundary, \texttt{batch\_clearing} performs endogenous aggregation and market clearing over the accepted joint orders.
The configured \texttt{uniform\_clearing} and \texttt{cash\_asset\_delivery} rules determine prices, allocations, and cash and asset transfers~\cite{han2026economic}.
Settlement updates the economic agents' private states and the firm's remaining requirement.
The resulting next-state prediction under the market mechanism is written as
\begin{equation}
W_{t+1}=\mathcal T_{\mathcal O}(W_t,A_t),
\end{equation}
where $\mathcal T_{\mathcal O}$ computes the next economic state from the current state and joint orders by executing endogenous clearing, settlement, and state updates under the institutional environment $\Gamma_t$.

The updated world provides the firm's predicted next runtime state $\hat S_{t+1}^{\mathrm{firm}}$.
Before order submission, the EWM repeats this transition over possible economic agent states and joint orders to produce the next-state distribution returned to the Solver.
For example, an order covering the full requirement can receive a partial fill when supply, limit prices, or exposure constraints restrict the trade.
The predicted fills and account changes can then be compared with the observations obtained by the firm's Harness after actual execution.
Outcome Prediction therefore answers the question: \emph{What is likely to happen after this action?}

\paragraph{Impact Prediction.}
Outcome Prediction estimates the immediate consequence of an action.
If the agent selects actions only according to their immediate outcomes, the decision process can easily become greedy and overlook their downstream effects.
Impact Prediction therefore evaluates how the resulting state contributes to the remaining task under a specified continuation policy.
Given a predicted next state $\hat S_{t+1}$ and the task goal $g$, together with a continuation policy $\pi$, it estimates the future value of reaching that state:
\begin{equation}
\hat v_{t+1}=g_\psi(\hat S_{t+1},g;\pi).
\end{equation}
More generally, this value can be interpreted as the expected future task utility conditioned on reaching $\hat S_{t+1}$ and following $\pi$:
\begin{equation}
V(\hat S_{t+1};g\mid\pi)
=
\mathbb E
\left[
\text{future task utility}
\mid
\hat S_{t+1},g,\pi
\right].
\end{equation}
For the firm, $g_\psi$ estimates this value by continuing the purchase policy in the EWM from the predicted remaining requirement, cash, and number of rounds.
A low-cost fill in the current round may still leave a large shortfall close to the deadline.
A larger current purchase may reduce that shortfall while consuming more budget.
The continuation policy and predicted later endogenous market responses determine how these outcomes contribute to task completion, future cost, and risk.
Impact Prediction therefore answers: \emph{Is this predicted outcome useful for completing the task?}

\paragraph{Trajectory Simulation and Evaluation.}
Outcome Prediction focuses on the immediate consequence of a single action, while Impact Prediction estimates the future value of the resulting state.
Trajectory Simulation and Evaluation further extends this reasoning to a complete candidate plan.
Over a planning horizon of $H$ steps, each counterfactual rollout produces a possible trajectory under the candidate policy $\pi$:
\begin{equation}
\begin{aligned}
\hat\tau_{\pi} &= \Big(S_t, a_t, \hat S_{t+1}, a_{t+1}, \ldots, a_{t+H-1}, \hat S_{t+H} \Big),\\
a_{t+k}&=\pi(\hat S_{t+k}),\qquad k=0,\ldots,H-1.
\end{aligned}
\end{equation}
The initial predicted state is $\hat S_t=S_t$.
For the purchase task, these states are the firm's runtime views, and $H$ is the number of remaining market rounds.
The EWM generates each trajectory by repeating the one-round prediction process across those rounds.
The firm adjusts its simulated orders using the new simulated observations, while households and banks update their belief states and act again from their updated information channels.
The predicted trajectory can then be evaluated as a whole.
The distribution of these trajectories supports the expected plan evaluation
\begin{equation}\label{eq:ewm_plan_value}
\widehat J(\pi;g\mid S_t^{\mathrm{firm}})
=\mathbb E_{\widehat\tau\sim\mathsf{EWM}_\eta(\cdot\mid S_t^{\mathrm{firm}},\pi;\mathcal O)}
\bigl[h_\phi(\widehat\tau,g)\bigr],
\end{equation}
where $h_\phi$ evaluates a trajectory using the task goal and the Metric Definitions supplied by the OWM.
Purchase cost and remaining requirement are computed from the trajectory using these Metric Definitions.
The expectation includes uncertainty about compatible initial worlds and simulated economic agent decision rules.
The Trajectory Simulation and Evaluation mode can be used in two ways:
\begin{itemize}
  \item \textit{First, trajectory simulation can support the solver during plan generation.}
  The solver can then use these simulated trajectories $\hat\tau_{\pi}$ to compare, prune, or prioritize candidate plans before actual execution.
  For the firm, the Solver compares the purchase policies by their predicted completion, cumulative cost, and risk and selects the current order.
  The Harness submits this order and records the observed fills and updated market information for the next decision.
  \item \textit{Second, trajectory simulation can support human decision making.}
  The user may assign different priorities to task completion, cost, and risk.
  In such cases, the agent can generate several candidate plans and simulate the likely trajectory of each.
  Their predicted outcomes, costs, risks, and other relevant consequences can then be presented to the user for comparison.
\end{itemize}

\begin{figure*}[t]
    \centering
    \includegraphics[width=0.9\textwidth]{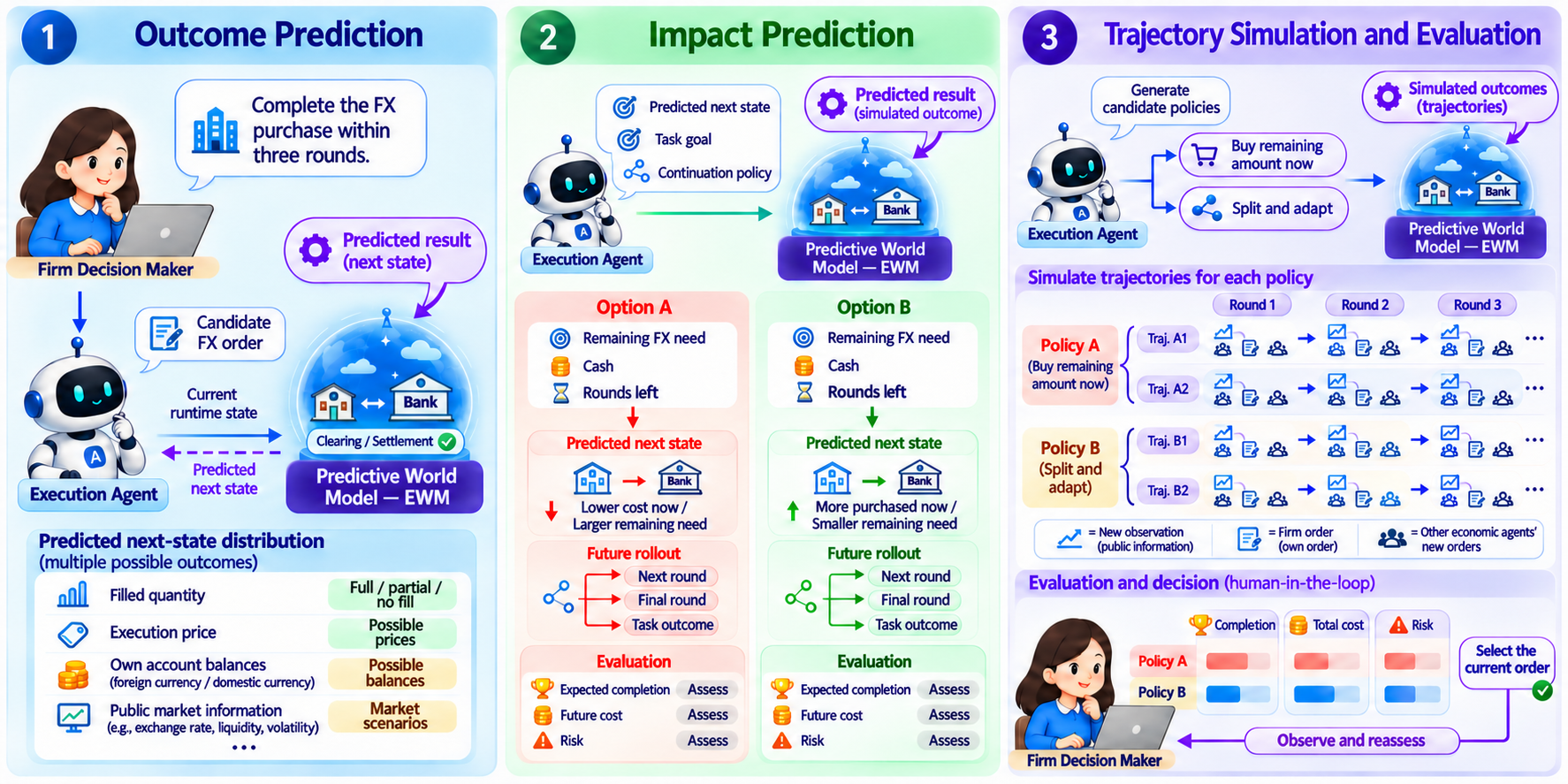}
    \caption{Three operating modes of the OWM-based Predictive World Model illustrated by a firm's foreign exchange purchase.
    The model predicts immediate outcomes as state distributions, evaluates their long-term impact under a continuation policy, and simulates complete candidate trajectories for each purchase policy to support solver optimization and human decision making.}
    \label{fig:owm_predictive_world_model}
\end{figure*}

Together, the three modes form a progressive prediction hierarchy:
\begin{equation}
\boxed{
\begin{aligned}
\text{Outcome Prediction}
&:\quad
(S_t,a_t)
\rightarrow
\hat S_{t+1},
\\
\text{Impact Prediction}
&:\quad
(\hat S_{t+1},g,\pi)
\rightarrow
\hat v_{t+1},
\\
\text{Trajectory Simulation}
&:\quad
(S_t,\pi,g)
\rightarrow
(\hat\tau_{\pi},\hat J_{\pi}).
\end{aligned}
}
\end{equation}
The first mode predicts the consequence of an action, the second evaluates the task-level significance of that consequence, and the third combines these capabilities to assess complete candidate solutions.
Figure~\ref{fig:owm_predictive_world_model} illustrates the three operating modes of the OWM-based Predictive World Model, showing how it supports action-level prediction, forward-looking value estimation, and trajectory-level simulation and evaluation.

\subsection[Training, Calibration, and Real-World Alignment]{Training, Calibration, and Real-World Alignment}
\label{sec:predictive_training}

The implementation of the OWM-based Predictive World Model consists of three components: execution data collection, predictive model training and calibration, and predictive model inference with co-evolution and real-world alignment.
The first provides empirical evidence of how the world responds to agent actions.
The second trains economic agent decision rules and calibrates environment parameters from this evidence.
The third integrates these predictions into the orchestration and control mechanism of the OWM-native Harness and uses execution feedback for co-evolution and real-world alignment to improve solution search and decision making.

\subsubsection{Execution Data Collection}

The predictive world model is trained on execution data collected from two complementary sources: historical interaction records from existing agent environments and online execution traces generated by the OWM-native Harness.
Both sources provide observations of action-conditioned state transitions and task outcomes, which are organized into a unified trajectory dataset.

Let the $i$-th execution trajectory be defined as
\begin{equation}
\tau^{(i)}
=
\left(
S_0^{(i)},a_0^{(i)},S_1^{(i)},
\ldots,
a_{T_i-1}^{(i)},S_{T_i}^{(i)}
\right),
\end{equation}
where $S_t^{(i)}$ denotes the observed runtime state, $a_t^{(i)}$ is the executed action, and $T_i$ is the trajectory horizon.
Each trajectory is associated with a task goal $g^{(i)}$ and an execution record $m^{(i)}$, which may contain task completion status, execution costs, latency, failures, and user feedback, together with the policy configuration and the applicable ontology and model versions.
The complete dataset is represented as
\begin{equation}
\mathcal D_{\mathrm{exec}}
=
\left\{
\left(
\tau^{(i)},g^{(i)},m^{(i)}
\right)
\right\}_{i=1}^{N}.
\end{equation}
Both successful and failed executions are retained, including rejected orders, partial fills, and unmet task requirements.

The information in each record depends on the environment and the recording permissions.
For the purchase task, the firm's Harness records its runtime state, submitted order, execution result, and next runtime state, giving transitions $(S_t^{\mathrm{firm}},a_t^{\mathrm{firm}},S_{t+1}^{\mathrm{firm}})$.
A shared simulation runtime or a reference market with complete logs can additionally provide $(W_t,A_t,W_{t+1})$ for learning economic agent decision rules and calibrating environment parameters.
Simulation records describe the configured economy, while external observations support real-world alignment against the actual market.

To support the three operating modes of the predictive world model, the collected trajectories are transformed into three corresponding training datasets.
\begin{itemize}
  \item \textit{Outcome Prediction.} Each observed transition provides a supervised sample for learning the action-conditioned state transition function:
  \begin{equation}
  \mathcal D_{\mathrm{out}}
  =\left\{(S_t^{(i)},a_t^{(i)},S_{t+1}^{(i)})\right\}.
  \end{equation}
  The training target is the observed next state $S_{t+1}^{(i)}$, which provides direct supervision for predicting the consequences of an action.
  In the purchase task, this target contains the firm's observed fills, account changes, and public market information.

  \item \textit{Impact Prediction.} To construct value supervision, each state is associated with a target $v_t^{(i)}$ that measures its contribution to completing the remaining task.
  This target can be derived from subsequent task outcomes, accumulated rewards, execution costs, or human evaluations under the recorded continuation policy $\pi^{(i)}$.
  The resulting dataset is
  \begin{equation}
  \mathcal D_{\mathrm{impact}}
  =\left\{(S_t^{(i)},g^{(i)},\pi^{(i)},v_t^{(i)})\right\}.
  \end{equation}
  For the firm, the state records its remaining requirement, cash, rounds, and relevant history.
  The policy configuration identifies how subsequent orders were selected, including any recorded replanning.

  \item \textit{Trajectory Simulation and Evaluation.} Each complete execution trajectory can be associated with an overall task utility and additional performance measures.
  Let
  \begin{equation}
  y^{(i)}=\left(J^{(i)},C^{(i)},T^{(i)},R^{(i)}\right),
  \end{equation}
  where $J^{(i)}$ denotes task utility, $C^{(i)}$ is the total execution cost, $T^{(i)}$ is the execution time, and $R^{(i)}$ represents a task-specific risk measure.
  The corresponding training dataset is
  \begin{equation}
  \mathcal D_{\mathrm{traj}}
  =\left\{(S_0^{(i)},\pi^{(i)},g^{(i)},y^{(i)})\right\}.
  \end{equation}
  Here, $\pi^{(i)}$ identifies the recorded policy, and $y^{(i)}$ is computed from its observed execution trajectory $\tau^{(i)}$.
  For the purchase task, these labels summarize completion, cumulative purchase cost, duration, and risk.
\end{itemize}
The three datasets can be derived from the same underlying execution records, although their target variables require different forms of supervision.
State transitions are directly observed, whereas state-value targets and trajectory-level measures may require aggregating subsequent outcomes or applying task-specific evaluation functions.

\subsubsection[Predictive Model Training and Calibration]{Predictive Model Training and Calibration}

The predictive world model can be trained using the execution datasets collected by the OWM-native Harness.
In the economic implementation, $f_\theta$ uses EWM transitions to predict the next state, $g_\psi$ evaluates continuation rollouts, and $h_\phi$ scores trajectories using the OWM Metric Definitions and task goal.
The parameters $\theta$ and $\psi$ correspond to the groups of parameters in $\eta$ used by the state and value functions, respectively.
The parameters $\phi$ specify the evaluation conventions supplied by the OWM and task goal.

For economic agents with recorded observations and orders, training pairs each agent's information channels with its observed order direction, quantity, or price to learn its decision rule $\mu_\eta^i$.
For economic agents with relatively structured states and actions, a dedicated neural network can be trained directly on the collected execution data.
For environments involving heterogeneous tools, textual observations, and semantically rich states, a pretrained LLM can be fine-tuned for next-action prediction from the agent's available information.
Evidence of behavioral biases and corrections in LLM economic decisions further motivates calibrating simulated economic agents against observed responses~\cite{bini2025behavioral}.
To calibrate environment parameters, the EWM executes the endogenous clearing and settlement rules specified by the OWM and compares the resulting next-state predictions with the observed transitions.
The differences between predicted and observed outcomes guide parameter adjustments.
For records from the firm's Harness, the calibration targets are its observed fills, account changes, and public market information.

\begin{figure*}[t]
    \centering
    \includegraphics[width=.9\textwidth]
    {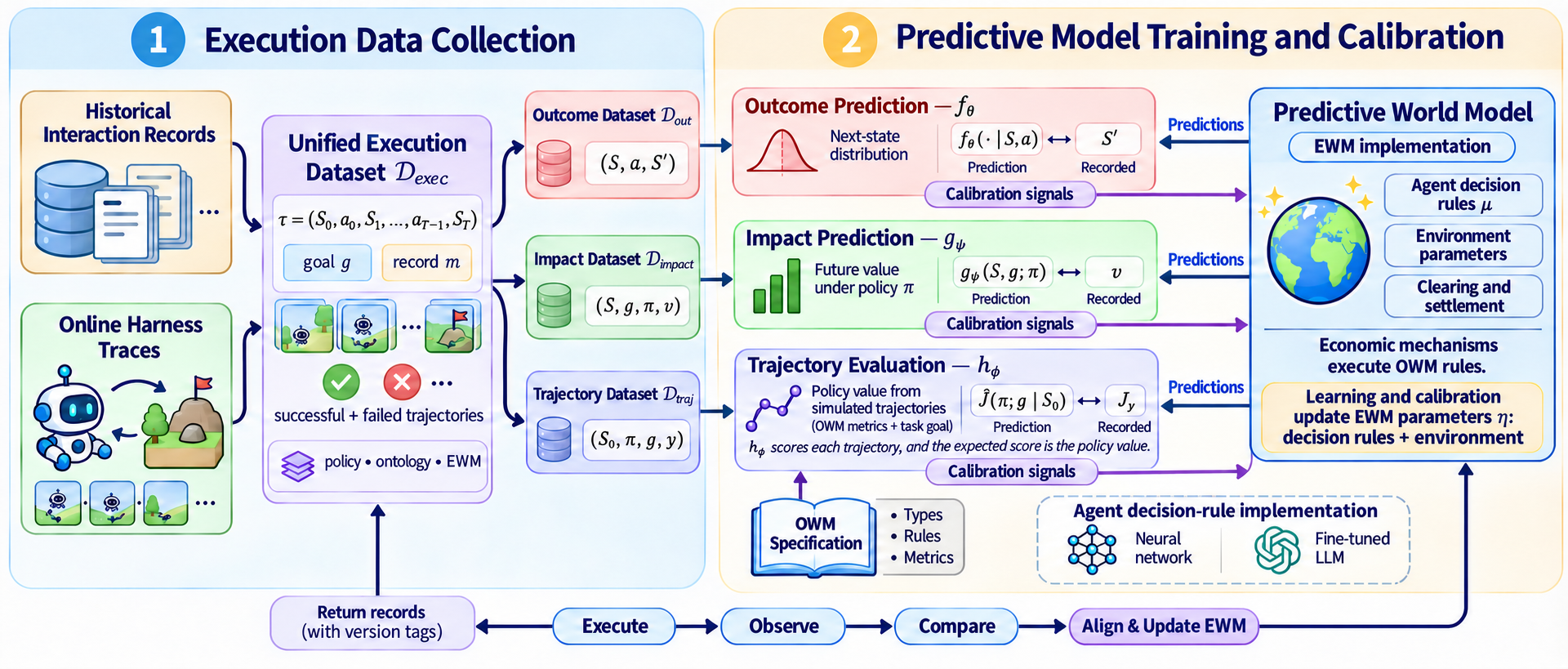}
    \caption{Data collection and training of the OWM-based Predictive World Model.
    Execution trajectories are transformed into three types of training data for state transition prediction, task value estimation, and trajectory-level evaluation, guiding EWM decision-rule learning, environment calibration, and real-world alignment with trajectory scores defined by OWM metrics and the task goal.}
    \label{fig:predictive_model_training}
\end{figure*}

\paragraph{Optimization Objectives.}
The predictive world model is trained to optimize three complementary objectives, corresponding to state transition prediction, long-term task value estimation, and trajectory-level outcome evaluation.
For the EWM implementation, the three datasets provide the following objectives for fitting and calibrating the EWM parameters $\eta$:
\begin{equation}
\begin{aligned}
\mathcal L_{\mathrm{out}}(\eta)
&=\mathbb E_{(S,a,S')\sim\mathcal D_{\mathrm{out}}}
  [\ell_f(f_\theta(\cdot\mid S,a),S')],\\
\mathcal L_{\mathrm{impact}}(\eta)
&=\mathbb E_{(S,g,\pi,v)\sim\mathcal D_{\mathrm{impact}}}
  [\ell_v(g_\psi(S,g;\pi),v)],\\
\mathcal L_{\mathrm{traj}}(\eta)
&=\mathbb E_{(S_0,\pi,g,y)\sim\mathcal D_{\mathrm{traj}}}
  [\ell_J(\widehat J(\pi;g\mid S_0),J_y)],
\end{aligned}
\end{equation}
where $J_y$ is the task-utility component of $y$.
The state loss compares the predicted next-state distribution with observed transitions, and the value loss compares continuation forecasts with the recorded task outcomes.
When task completion is the main objective, successful and failed trajectories provide binary observations for learning and checking the predicted completion probability.
The trajectory loss compares the expected policy value computed from EWM rollouts, as in Eq.~\eqref{eq:ewm_plan_value}, with the observed utility of the recorded policy.
Cost, duration, and risk can also be compared separately using their recorded values in $y$, allowing the Solver or user to apply different preferences during plan selection.
These objectives capture three complementary prediction tasks: learning state transitions, estimating future state value, and evaluating complete plans.
They can be optimized separately or jointly, depending on the model architecture and available supervision.
Figure~\ref{fig:predictive_model_training} illustrates the data collection and training process of the OWM-based Predictive World Model.

\Needspace{12\baselineskip}
\subsubsection[Predictive Inference, Co-evolution, and Real-World Alignment]{Predictive Inference, Co-evolution, and Real-World Alignment}

At runtime, the Harness combines predictive queries with Solver analysis, action execution, and observation.
The process connects predictive inference with actual execution and observation:
\begin{equation}
\boxed{
\begin{aligned}
\text{Predictive Inference}
&\rightarrow \text{Solver Analysis}\\
&\rightarrow \text{Solution Orchestration}\\
&\rightarrow \text{Execution and Observation}.
\end{aligned}
}
\end{equation}
For the firm, predictive inference generates possible visible outcomes under candidate policies.
The predictive model supplies the estimates, while the Solver applies the task objective and optimization strategy to determine which alternatives should be retained or selected.
The Harness checks the selected current order against the actual runtime state, submits it through the available market interface, and records the result.
The policy is evaluated again after the new observation rather than committing the firm to all simulated orders.

\paragraph{Monitoring and Replanning Within a Task.}
After execution, the Harness applies the monitoring mechanism in Section~\ref{sec:owm_boundary} to the predicted distribution and the firm's observed next runtime state:
\begin{equation}
m\left(f_\theta(\cdot\mid S_t^{\mathrm{firm}},a_t^{\mathrm{firm}}),S_{t+1}^{\mathrm{firm}}\right)\rightarrow\delta_t,
\qquad \delta_t>\delta_{\max}
\end{equation}
A deviation above $\delta_{\max}$ triggers adaptation or replanning using the updated state.
For example, $m$ can measure deviation from a prediction interval or use a discrepancy score based on predictive likelihood.
A single unexpected fill may require changing the remaining orders without establishing that the model itself should be updated.

\paragraph{Co-evolution and Real-World Alignment Across Tasks.}
Across repeated interactions, co-evolution updates internal adaptive components while real-world alignment anchors the EWM to external empirical observations~\cite{han2026economic}.
Persistent discrepancies across subsequent records provide evidence for diagnosing and revising the predictive components.
For example, repeated overprediction of available FX supply may indicate that simulated bank decision rules or an environment parameter no longer match observed conditions.
Component updates are based on the available evidence.
Multiple explanations for a discrepancy can remain compatible with the firm's observations.
The accumulated records are used to update the decision-rule and environment parameters $\eta$.
Changes to current values of an already represented rule, such as an exposure limit, update the institutional environment $\Gamma_t$ using the relevant source evidence.
New rule structures, interface definitions, or semantic conventions require a revision of $\mathcal O$ through the validation and grounding procedures in Section~\ref{sec:owm_validation}.
Ordinary changes in balances, holdings, or fills update runtime state.

Before integration, a candidate update is compared with the current version on subsequent records that were not used to construct or train the update.
It is accepted when predictive performance improves and the applicable feasibility, accounting, and mechanism checks do not degrade.
Rule-structure and interface changes additionally follow the existing OWM validation and grounding requirements.
Accepted component and ontology versions are recorded with later execution data, and further feedback can motivate revision or reversion.
This provides an online alignment loop from counterfactual rollout to execution, observation, diagnosis, and validated update.
Aligning the EWM prediction components is distinct from revising the ontology-construction procedure itself, which remains the Recursive Self-Improvement process described in Section~\ref{sec:owm_rsi}.

Prediction-guided selection and execution feedback are organized through the OWM-native Harness:
\begin{equation}
\boxed{
\begin{aligned}
\text{OWM-native Harness}
={}&
\underbrace{
\left(
\text{Solver}
+
\text{Predictive World Model}
\right)
}_{\text{Orchestration and Control}}
\\
&+
\text{Execution Runtime}
\\
&+
\text{State/Monitoring Infrastructure}.
\end{aligned}
}
\end{equation}
Through this integration, the predictive world model estimates future consequences, the Solver uses these predictions to guide optimization, and the Harness executes the selected actions and records their outcomes.
These observations support subsequent decisions within the task and co-evolution and real-world alignment across tasks.

\section{Discussion}

\subsection{From Information Exposure to Explicit World Representation}

The central proposition of OWM is that reliable agent operation requires more than access to relevant information.
It also requires an explicit representation of the world within which the agent is expected to act.
Existing mechanisms such as prompts, retrieval, tool schemas, and interaction memory address different aspects of environmental information access.
OWM does not seek to replace these mechanisms.
Instead, it provides a common representational structure within which their outputs can be organized and interpreted.

This distinction is important because information availability and world understanding are not equivalent.
A tool description may explain how to invoke an API, but it does not necessarily specify how the API relates to other resources, which preconditions must hold, or how its effects influence subsequent actions.
Similarly, retrieval may provide the information relevant to a current step without establishing whether the retrieved information is sufficient to complete the entire task.
OWM addresses these limitations by making entities, relations, actions, transitions, constraints, and semantic definitions explicit within a shared model.

The resulting representation also changes how agent capabilities can be organized.
Instead of treating each tool as an isolated capability, the agent can reason about tools as elements of a structured world.
Their relationships and operational dependencies can be represented alongside the conditions under which they can be used.
This provides a basis for composing actions into feasible paths and for checking those paths against a common representation of the environment.
In economic settings such as token-based platform finance~\cite{cong2022token}, this representation can connect economic agents, assets, and financing rules with the actions and constraints governing their interactions.

\subsection{World Boundaries as an Operational Principle}

The explicit representation of world boundaries is a distinguishing aspect of OWM.
An agent operates in a bounded environment even when its underlying LLM possesses broad general knowledge.
The model may generate a plausible description of a resource or action that is not available in the current environment.
Without an explicit mechanism for distinguishing general plausibility from operational availability, such descriptions may enter a plan and lead to failed execution.

OWM addresses this problem by defining a feasible space over which planning and execution are organized.
The Harness grounds the relevant OWM elements in accessible resources and checks whether proposed actions satisfy the applicable preconditions, transitions, and constraints.
In this architecture, the LLM remains responsible for reasoning and proposing solutions, while the OWM and Harness provide the structure and runtime mechanisms required to constrain those solutions.

However, an explicit boundary should not be interpreted as a guarantee of complete knowledge about the environment.
A resource may be temporarily unavailable, an interface may change, or a previously unknown capability may be discovered.
The boundary represented by an OWM is therefore best understood as a maintained description of the agent-accessible world, grounded in currently available evidence, rather than an immutable or universally complete description of reality.
Reliable operation requires continuous validation and updates as the environment changes.

\subsection{Construction, Grounding, and Evolution}

The practical value of OWM depends on the quality of its construction.
A model that omits important resources, misinterprets an action, or encodes an incorrect constraint can restrict useful behavior or permit invalid operations.
OWM construction is therefore not simply a process of extracting concepts and relations.
It must also establish whether the extracted descriptions are supported by evidence, how they relate to existing elements, and whether they can be grounded in the operational environment.

The proposed construction framework addresses these requirements through heterogeneous resource processing, OWM-guided extraction, validation, grounding, and continual evolution.
The resource taxonomy allows different extraction strategies to be applied according to the structure and semantic richness of the available evidence.
Validation helps identify inconsistencies and unsupported claims, while grounding links abstract elements to concrete resources when operational access is required.
Continual evolution accommodates changes in resource availability, interfaces, and environmental rules.

Recursive Self-Improvement extends this process by considering not only how the OWM should be revised, but also how its construction strategy can be improved.
This distinction is useful: an incomplete OWM may result from missing source information, an inadequate extraction method, a failed semantic alignment, or insufficient validation.
These causes require different remedies.
A construction process that evaluates its own outcomes can use such evidence to guide targeted revisions rather than repeatedly rebuilding the entire model.

Nevertheless, automated construction introduces challenges that require further investigation.
Natural-language resources may be ambiguous or contradictory, and the same term may have different meanings across systems.
Some operational rules may be implicit in organizational practice rather than documented explicitly.
In such cases, automated extraction alone may be insufficient.
Cross-source verification, provenance tracking, confidence-aware validation, and human review may be necessary, particularly when incorrect constraints could cause consequential execution failures.

\subsection{Predictive World Models and Optimization}

OWM specifies the feasible world in which an agent acts, but feasibility alone does not determine which feasible solution is best.
Multiple action paths may satisfy the same constraints while differing substantially in their future outcomes, costs, risks, and contributions to task completion.
The predictive world model addresses this distinction by providing forward estimates that help a Solver compare alternatives before executing them.

The three operating modes correspond to different levels of decision making.
Outcome Prediction estimates the immediate state transition associated with a candidate action.
Impact Prediction evaluates the longer-term significance of the resulting state with respect to the task goal.
Trajectory Simulation and Evaluation extends these capabilities to complete action paths, allowing their predicted consequences to be compared as a whole.
Together, they provide information for both local action selection and higher-level plan evaluation.

This design separates three complementary responsibilities.
The OWM defines the feasible solution space; the predictive world model estimates the possible consequences of candidate decisions; and the Solver searches for and selects a solution according to the task objective.
The predictive model is therefore not a substitute for the Solver.
Its role is to improve the information available during optimization, potentially reducing unnecessary search and expensive interactions with the real environment.

The benefits of this approach depend on prediction quality and the cost of obtaining predictions.
If the model is poorly calibrated, it may systematically favor plans that appear promising in simulation but perform poorly in practice.
Repeated model-based search may also accumulate prediction errors over long trajectories.
Furthermore, model inference itself consumes computational resources.
The practical benefit must therefore be assessed in terms of the overall trade-off between prediction accuracy, inference cost, search efficiency, and real-world execution cost.
Prediction should guide exploration rather than eliminate the need for observation and verification.

In the EWM implementation, prediction quality also depends on the information available to initialize the simulated economic world.
The firm observes its own private accounts and aggregate public market information through its information channels, while other economic agents' private states, belief states, and simultaneous orders remain uncertain.
Counterfactual rollouts must therefore be interpreted under the hidden-state scenarios and calibrated decision rules that generated them.

Historical fit does not establish that decision rules remain valid after market conditions or institutional rules change.
An exposure-limit change may require updating the institutional environment $\Gamma_t$ and recalibrating affected decision rules, while a new rule structure or interface requires OWM validation and grounding.
Internal simulated rollouts support co-evolution and adaptation.
External observations provide the evidence needed for real-world alignment, detecting and correcting disagreement with the actual market~\cite{han2026economic}.
Online lending illustrates feedback between behavior and learning, as borrower-side text generation changes the information available to lenders and the data used to retrain their models~\cite{cong2024writing}.
The EWM/DDGE framework formalizes economic consistency when behavior, data generation, and learned environments are jointly endogenous~\cite{cong2025ewmddge}.

For multi-objective tasks, trajectory evaluation also raises a question about the relationship between predicted outcomes and user preferences.
A single scalar objective may not adequately represent trade-offs among cost, time, risk, and subjective preferences.
In such cases, the model can predict multiple outcome dimensions, leaving the Solver or human user to apply the relevant preferences.
This enables predictive simulation to support decision making without assuming that every task has a uniquely defined optimal solution.

\section{Conclusion}

This paper presents Ontology World Models as a framework for making the agent-accessible world explicit and operationally actionable.
We argue that a central limitation of current LLM agents is not merely insufficient access to environmental information, but the lack of a unified representation of what exists, how entities and actions are related, which operations are permitted, and where the boundary of the accessible world lies.

To address this limitation, we organize OWM into World Vocabulary, World Grammar, and World Semantics, providing a structured description of entities, relationships, actions, transitions, constraints, and their meanings.
We develop an OWM-native Agent architecture that separates world specification from runtime realization, and we describe mechanisms for grounding, execution, monitoring, and memory.
We further introduce a construction and evolution framework that combines heterogeneous resource processing, knowledge extraction, validation, grounding, continual updates, and recursive self-improvement.

Finally, we extend OWM with a predictive world model for estimating action outcomes, future task value, and the consequences of candidate plans through counterfactual rollouts, with an EWM providing a concrete implementation with calibration and real-world alignment in economic environments.
By supplying forward-looking information to the Solver, this model provides a principled mechanism for comparing candidate solutions before real-world execution.

The broader perspective is that reliable agents need not only reasoning capabilities and access to tools, but also an explicit account of the world in which their decisions must be realized.
OWM offers a framework for connecting world representation, constrained action, and predictive decision making.
Establishing its practical effectiveness will require systematic empirical evaluation across diverse environments, with particular attention to model quality, execution reliability, and computational cost.
We view this work as a step toward agents that can reason not only about what they want to achieve, but also about what is possible, what is permitted, and what is likely to happen within the world they are able to act upon.

\bibliographystyle{plain}
\bibliography{ref}

\end{document}